\documentclass[11pt,a4paper]{article}

\usepackage{polyu-vclab}

\usepackage{lipsum}                % placeholder text, remove for real paper
\usepackage{amsmath}
\usepackage{booktabs}
\usepackage{multirow}
\usepackage[numbers,sort&compress]{natbib}
\setPartnerLogo{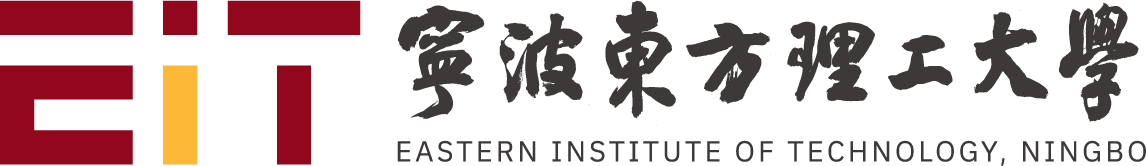}
\setEyebrow{Preprint}
\setPreprintDate{December 2026}
\setRunningLabs{PolyU VCLab}
\setReportTag{The Hong Kong Polytechnic University\enspace\textperiodcentered\enspace Eastern Institute of Technology, Ningbo}

\papertitle{Robust3R: Degradation-Robust Feed-Forward~3D~Reconstruction}

\paperauthors{%
  Kai~Guan\affilmark{1,2}\hfill
  Shuangkang~Fang\affilmark{2}\hfill
  Pengfei~Wang\affilmark{1}\hfill
  Wentao~Zhu\affilmark{2}\correspondmark\hfill
  Lei~Zhang\affilmark{1}\correspondmark%
}
\paperaffil{%
  \affilmark{1}\,The Hong Kong Polytechnic University\qquad
  \affilmark{2}\,Eastern Institute of Technology, Ningbo%
}
\papernotes{%
  \correspondmark\,Corresponding author\hfill
  \tcbset{boxsep=0pt}%
  \vclabbadge{Project Page}{https://polyu-vclab.github.io/Robust3R/}\enspace
  \vclabbadge{Hugging Face}{https://huggingface.co/VCLab-PolyU/Robust3R}\enspace
  \vclabbadge{Code}{https://github.com/PolyU-VCLab/Robust3R}%
}

\hypersetup{%
  pdftitle={Robust3R: Degradation-Robust Feed-Forward 3D Reconstruction},
  pdfauthor={Kai Guan, Shuangkang Fang, Pengfei Wang, Wentao Zhu, Lei Zhang}%
}

\paperbadges{}

\paperteaser{%
  \captionsetup{type=figure}
  \noindent\includegraphics[width=\linewidth]{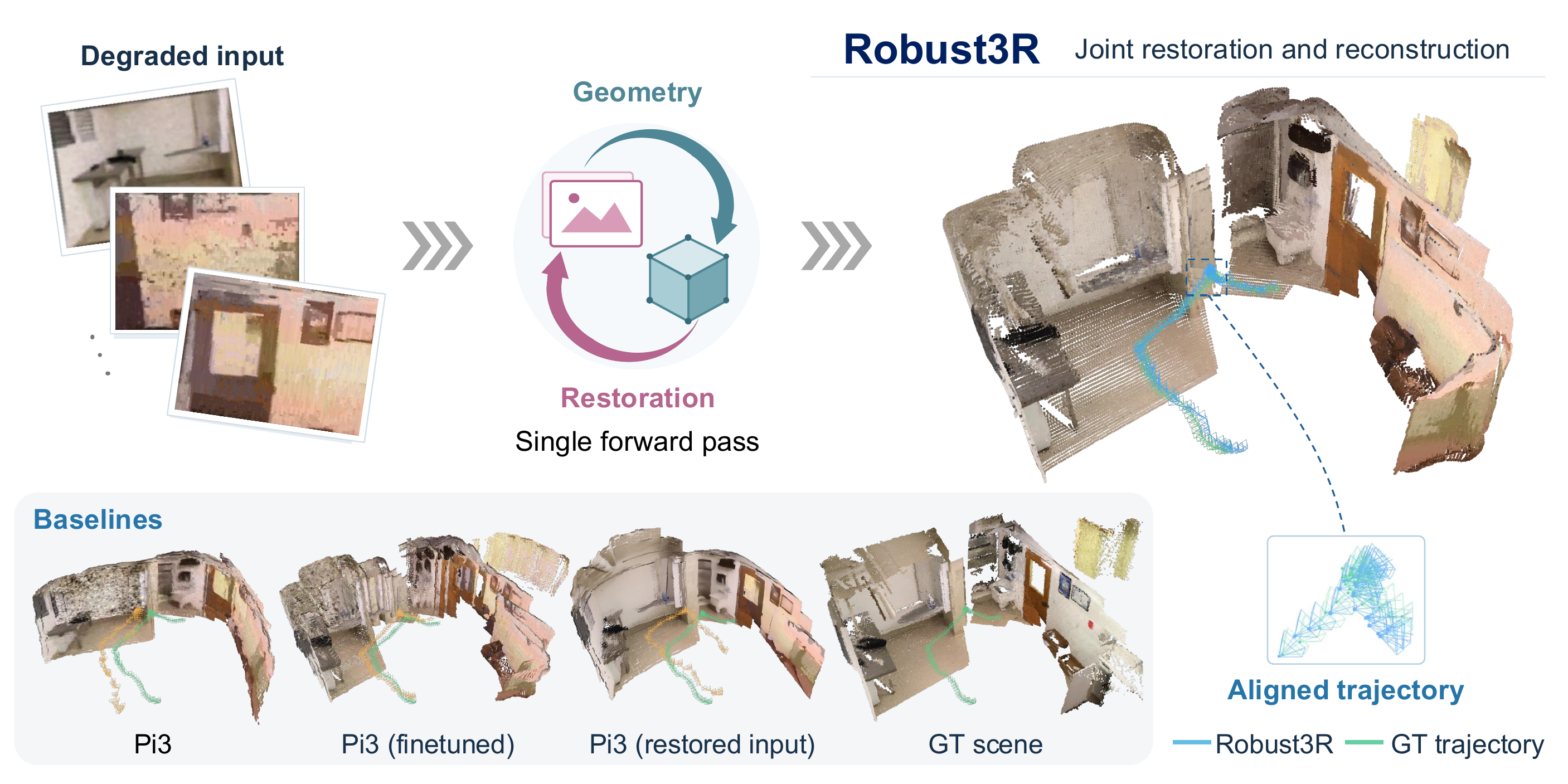}\par
  \caption{\textbf{Robust3R: Joint restoration and reconstruction from degraded videos.} Given degraded input frames, Robust3R exchanges features between restoration and geometry to recover geometry-consistent appearance, coherent 3D structure, and accurate camera poses in a \textbf{single forward pass}. The resulting reconstruction exhibits coherent surfaces, while its camera trajectory (blue) closely aligns with the ground truth (green). The baselines shown at the bottom (orange trajectories) demonstrate limited performance: applying Pi3~\cite{wang2026pi} directly produces fragmented geometry and severe trajectory drift; fine-tuning Pi3 on degraded videos produces broken surfaces and a misaligned trajectory; and pre-processing the inputs with SparkVSR~\cite{yu2026sparkvsr} before reconstruction introduces restoration artifacts that lead to inconsistent geometry and trajectory errors. The ground-truth scene is included for reference.}\label{fig:teaser}%
}

\newcommand{\appref}[1]{\hyperref[sec:supp_#1]{Appendix~\ref*{sec:supp_#1}}}

\begin{document}
%==========================================================================

\maketitleVCLab

%-----------------------------------------------------------
% Abstract -- bordered box with red left bar (VCLab mission style)
%-----------------------------------------------------------
\begin{vclabAbstract}
\noindent\textbf{Abstract.}\;
Feed-forward 3D reconstruction models can efficiently recover camera motion and dense scene geometry, but their predictions deteriorate substantially when videos undergo unknown compound degradations. Fine-tuning on degraded data can impair performance on clean inputs, whereas restoration-based pre-processing often introduces artifacts into multi-view geometric reasoning. We present \textbf{Robust3R}, a framework that integrates pretrained geometric foundation models with video restoration priors to achieve resilient reconstruction while preserving clean-scene performance. Robust3R operates through three progressive stages: (1) Cross-Quality Camera Distillation transfers camera representations and relative motion from a frozen clean teacher, restoring the cross-view consistency disrupted by degradations; (2) Restoration-Guided Depth Distillation further injects multi-level spatiotemporal restoration features into geometric decoding, complementing these global relations with fine-grained surface geometry; and (3) Geometry-Guided Appearance Restoration uses the recovered geometry and its confidence to refine restoration latents, providing geometry-consistent appearance for colored 3D reconstruction. Robust3R requires neither ground-truth camera poses nor depth annotations during training. At inference, it jointly recovers camera motion, dense scene geometry, and a restored video sequence from a degraded video in a single forward pass. Experiments across synthetic and real-world degradations demonstrate Robust3R's robust reconstruction performance under varying degradation severities.
The code and model are available at \url{https://polyu-vclab.github.io/Robust3R/}.
\end{vclabAbstract}

% \keywords{}

\section{Introduction}
\label{sec:intro}

Feed-forward 3D reconstruction models directly predict camera motion and dense scene geometry from videos in a single forward pass, avoiding costly per-scene optimization \cite{wang2026amb3r,huang2026gen3r,guan2026seeing,szymanowicz2025flash3d,wang2025vggt}. Despite strong performance on pristine benchmarks, they generally assume ideal visual conditions, whereas real-world videos often contain composite degradations such as sensor noise, motion blur, compression artifacts, and low-light corruption \cite{kappeler2016video,chan2021basicvsr,zhuang2026flashvsr,yu2026sparkvsr}. These degradations disrupt visual representations and cause failures in both geometry and appearance: as illustrated by using the direct Pi3 \cite{wang2026pi} baseline in Fig.~\ref{fig:teaser}, the camera trajectories drift, the dense point maps become fragmented, and the observed appearance loses structural fidelity. How to recover reliable geometry and visually consistent appearance from degraded videos, without pristine references at inference or 3D ground-truth supervision during training, remains an important yet very challenging problem.

There are two intuitive remedies to address this problem: fine-tuning the reconstruction model on degraded videos and restoring degraded inputs before reconstruction. However, neither fully resolves degradation-induced failures, as illustrated by the baselines at the bottom of Fig.~\ref{fig:teaser}. Low-quality (LQ) fine-tuning retains broken surfaces and trajectory errors and may impair performance on high-quality (HQ) inputs. Restoration-based pre-processing can suppress corruptions, but its artifacts may be misinterpreted as geometric evidence. Moreover, it exposes only restored frames to the geometry model, leaving internal degradation-aware features unused and restoration itself unconstrained by geometric structure. GARD~\cite{kim2026geometry} moves beyond input-level pre-processing by denoising DepthAnything3 (DA3)~\cite{lin2025depth} features for 3D reconstruction under motion blur. However, it targets a single degradation, does not explicitly preserve the pretrained reconstruction capability on HQ inputs, and provides limited interaction between degradation removal and geometric reasoning. A more general solution should preserve the 3D reconstruction model's pretrained capabilities while enabling restoration and geometry to exchange representations in both directions.

To resolve these challenges, we introduce \textbf{Robust3R}, a restoration-informed framework that couples frozen pretrained video restoration and feed-forward geometry backbones through hierarchical camera-to-depth distillation and geometry-guided restoration. Robust3R trains only lightweight adapters and interaction modules, requiring neither ground-truth camera poses nor depth annotations. We first propose Cross-Quality Camera Distillation (CQCD) to recover coarse but reliable cross-view relations under composite degradations. Because motion errors propagate across the sequence, CQCD uses a frozen clean-input teacher to align camera representations and relative motion while preserving the pretrained model's clean-input capability. We then propose Restoration-Guided Depth Distillation (RGDD) to recover the local evidence missing from camera-level alignment. It injects multi-level spatiotemporal VSR features through input- and decoder-level adapters and distills clean-teacher depth to recover fine-grained surface geometry. Finally, we propose Geometry-Guided Appearance Restoration (GGAR) to prevent restored appearance from becoming misaligned with reconstructed surfaces. GGAR uses confidence-gated geometry to refine the restoration latent and produce geometry-consistent colored reconstructions from degraded videos.

Our main contributions are summarized as follows:
\begin{itemize}
    \item We introduce Robust3R, a degradation-robust framework that synergistically couples feed-forward 3D foundation models with video restoration priors, enabling resilient 3D scene recovery under blind composite degradations while retaining performance comparable to the original model on pristine inputs.
    \item We develop a hierarchical distillation scheme progressing from coarse to fine. At the coarse level, CQCD aligns high-level camera relations to establish global cross-view consistency; at the fine level, RGDD transfers restoration-aware details and distills clean-teacher depth to refine surface geometry. GGAR then feeds confidence-gated geometric guidance back to appearance restoration, completing the bidirectional restoration--geometry interaction.
    \item Extensive evaluations across synthetic and real-world benchmarks demonstrate that Robust3R consistently maintains high-quality reconstruction across varying degradation severities, while retaining comparable accuracy on clean inputs.
\end{itemize}

\section{Related Work}
\label{sec:related}

\begin{figure}[!htbp]
    \centering
    \includegraphics[width=\linewidth]{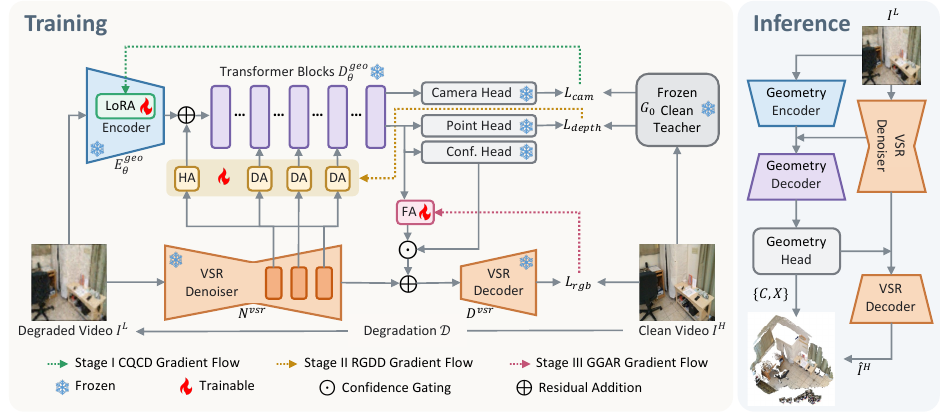}
    \caption{\textbf{Training and inference pipelines of Robust3R}. CQCD distills clean-teacher camera cues into encoder LoRA modules; RGDD injects multi-level VSR features through HA and DAs for dense depth refinement; and GGAR uses confidence-gated geometry to refine the VSR latent via FA. At inference, Robust3R predicts camera poses $\mathbf{C}$, dense point maps $\mathbf{X}$, and restored frames $\widehat{\mathbf{I}}^{\mathrm{H}}$ from a degraded video.}

  \label{fig:pipeline}
\end{figure}

\textbf{Feed-Forward 3D Reconstruction}.
Feed-forward 3D reconstruction models replace costly per-scene optimization by directly regressing geometric primitives in a single forward pass. Recent architectures infer unprojected point maps with dense confidence (DUSt3R~\cite{wang2024dust3r}, MUSt3R~\cite{cabon2025must3r}), aggregate temporal tokens across video sequences (Pi3~\cite{wang2026pi}, CUT3R~\cite{wang2025continuous}), or jointly predict metric depth and camera poses (VGGT~\cite{wang2025vggt}, MapAnything~\cite{keetha2026mapanything}). These models provide efficient and generalizable reconstruction but are predominantly trained and evaluated on high-quality observations. Their reliance on stable appearance and cross-view correspondences makes camera and dense geometry predictions vulnerable to real-world video degradations.

\noindent\textbf{3D Reconstruction with Degraded Inputs}.
Degradation-aware 3D reconstruction has mainly been studied in NeRF- and 3DGS-based methods \cite{li2026coherent,fang2026dropping,feng2026srr,jiang2026denoisesplat,pavan2026nova,fang2025nerfgs}, which mitigate motion blur or rendering artifacts through degradation modeling or diffusion priors but require per-scene optimization~\cite{mildenhall2021nerf,ma2022deblur,kerbl20233d,zhao2024bad,wu2025difix3d+}. Two straightforward strategies are to fine-tune a reconstruction model on degraded data \cite{liu2025lumos3d,guo2026dark3r} or to restore the input before reconstruction \cite{shen2024supergaussian,asthana2026splatsure,fang2024chat}. The former may impair performance on clean inputs, while the latter can pass restoration artifacts to the geometry model. GARD~\cite{kim2026geometry} denoises DA3~\cite{lin2025depth} features to jointly predict geometry and RGB, but it studies only motion blur, leaving its HQ-input performance of the denoised model unverified and lacking geometry-to-restoration feedback. Robust feed-forward reconstruction under the compound degradations commonly found in real-world videos therefore remains underexplored.

\noindent\textbf{Real-World Video Restoration}.
Blind real-world video restoration tackles unknown composite corruptions through deterministic recurrent regression~\cite{chan2022investigating,zheng2025efficient,chan2021basicvsr,chan2022basicvsr++} or generative diffusion models~\cite{sun2026one,zhuang2026flashvsr}. These methods exploit temporal information to remove blur, noise, compression artifacts, and other mixed degradations. Diffusion-based frameworks can synthesize photorealistic details but may introduce hallucinated textures~\cite{yu2026sparkvsr,guan2026restoration} or inter-frame structural inconsistencies. Moreover, conventional restoration models optimize appearance without explicit camera or multi-view geometric constraints. Connecting their degradation-aware representations to geometric reasoning, and in turn using recovered geometry to constrain restoration, remains a less-explored problem, which is the goal of this paper.

\section{Method}
As illustrated in Fig.~\ref{fig:pipeline}, Robust3R follows a progressive camera-to-depth distillation strategy for joint geometry and appearance recovery. In Stage~I (Sec.~\ref{sec:method_s1}), Cross-Quality Camera Distillation transfers high-level camera representations and relative motion from clean observations to establish coarse but reliable cross-view relations. In Stage~II (Sec.~\ref{sec:method_s2}), Restoration-Guided Depth Distillation complements these relations with fine-grained, degradation-aware appearance features from a video restoration model, refining local geometry and reducing cross-view surface misalignment. Together, the two stages establish global cross-view consistency before refining local geometry with restoration-aware details. In Stage~III (Sec.~\ref{sec:method_s3}), Geometry-Guided Appearance Restoration uses the recovered geometry to guide the restoration branch toward geometry-consistent appearance. At inference, the teacher and supervision branches are removed, and Robust3R predicts camera poses, dense point maps, and restored video frames in a single forward pass (see \appref{efficiency} for inference cost).

\subsection{Problem Definition}
\label{sec:method_problem}

Given a degraded video sequence $\mathbf{I}^{\mathrm{L}} = \{I_t^{\mathrm{L}}\}_{t=1}^{N}$, where $I_t^{\mathrm{L}} \in \mathbb{R}^{3 \times H \times W}$, our goal is to jointly recover the camera trajectory, dense 3D scene geometry, and a restored video sequence $\widehat{\mathbf{I}}^{\mathrm{H}} = \{\widehat{I}_t^{\mathrm{H}}\}_{t=1}^{N}$. We formulate the task as:
\begin{equation}
    \mathcal{F}\left(\{I_t^{\mathrm{L}}\}_{t=1}^{N}\right) = \left\{\left(\mathbf{C}_t, \mathbf{X}_t, \widehat{I}_t^{\mathrm{H}}\right)\right\}_{t=1}^{N},
    \label{eq:problem_def}
\end{equation}
where $\mathbf{C}_t$ denotes the camera-to-world pose of view $t$, $\mathbf{X}_t \in \mathbb{R}^{H \times W \times 3}$ is its local 3D point map whose third channel represents depth, and $\widehat{I}_t^{\mathrm{H}} \in \mathbb{R}^{3 \times H \times W}$ is the restored frame. Transforming each $\mathbf{X}_t$ by $\mathbf{C}_t$ yields the scene-level point map. During training, we form paired observations as $\mathbf{I}^{\mathrm{L}}=\mathcal{D}(\mathbf{I}^{\mathrm{H}})$, where $\mathbf{I}^{\mathrm{H}} = \{I_t^{\mathrm{H}}\}_{t=1}^{N}$ is an HQ sequence and $\mathcal{D}$ follows the composite degradation pipeline of Real-BasicVSR~\cite{chan2022investigating}. Because each pair shares the same scene and camera motion, a frozen model operating on the HQ sequence can supervise the degraded branch without ground-truth poses or depth.

\subsection{Cross-Quality Camera Distillation}
\label{sec:method_s1}

Composite degradations affect video frames unevenly, weakening the consistency of features across different views that correspond to the same scene content. Camera estimation is particularly vulnerable to this discrepancy because it must infer coherent motion from the entire sequence rather than process each view independently. We therefore introduce Cross-Quality Camera Distillation (CQCD), which transfers camera representations and relative motion from a frozen clean teacher to the degraded branch. By adapting the DINO-based image encoder through camera supervision, CQCD encourages degraded observations to reproduce the high-level cross-view relations inferred from their clean counterparts.

A frozen pretrained feed-forward 3D reconstruction model $G_0$ (\emph{e.g.}, Pi3~\cite{wang2026pi}) is employed to process the HQ sequence and provide an instance-specific clean anchor, while its degradation-adapted counterpart $G_{\theta}$ is used to process the paired LQ sequence. We decompose the geometry model into an image encoder $E^{\mathrm{geo}}$, a shared transformer decoder $D^{\mathrm{geo}}$, and geometry prediction heads. The two branches share the same pretrained weights, but the degraded branch uses a LoRA-adapted encoder $E_{\theta}^{\mathrm{geo}}$, where trainable LoRA modules are inserted into the query, key, value, and projection layers of the final encoder blocks. Its output tokens are denoted by $P_1=E_{\theta}^{\mathrm{geo}}(\mathbf{I}^{\mathrm{L}})$. We encourage the degraded branch to recover both the camera representation and the relative camera motion of the clean anchor. Denote by $(H_{\theta}^{\mathrm{L}},\mathbf{C}_{\theta}^{\mathrm{L}})$ and $(H_0^{\mathrm{H}},\mathbf{C}_0^{\mathrm{H}})$ the camera-decoder representations and predicted poses from the LQ and HQ sequences, respectively. The objectives are:
\begin{equation}
  \mathcal{L}_{\mathrm{repr}}
    = \mathcal{D}_{\cos}(H_{\theta}^{\mathrm{L}},H_0^{\mathrm{H}}), \quad
  \mathcal{L}_{\mathrm{pose}}
    = \mathcal{L}_{\mathrm{rel}}(\mathbf{C}_{\theta}^{\mathrm{L}},\mathbf{C}_0^{\mathrm{H}}), \quad
  \mathcal{L}_{\mathrm{cam}}
    = \lambda_h\mathcal{L}_{\mathrm{repr}}
     + \lambda_p\mathcal{L}_{\mathrm{pose}},
\label{eq:s1_alignment}
\end{equation}
where $\mathcal{D}_{\cos}$ measures token-wise cosine distance, while $\mathcal{L}_{\mathrm{rel}}$ compares relative rotation and translation across all frame pairs, with adjacent pairs upweighted (\appref{distillation_objectives}). The representation term aligns the high-level camera features of the two branches, whereas the relative-pose term directly constrains their predicted inter-frame motion. Since $G_0$ is frozen, its outputs serve as fixed distillation targets. Gradients update only the encoder LoRA parameters, with all pretrained encoder, decoder, and prediction-head parameters kept frozen.

\subsection{Restoration-Guided Depth Distillation}
\label{sec:method_s2}
CQCD restores global cross-view consistency, but camera-level distillation does not directly recover the fine-grained spatial evidence required for dense depth. This limitation becomes pronounced when the type and severity of degradation vary across views: local details are lost differently in each frame, leading to inconsistent surface predictions that appear misaligned, duplicated, or stratified after point-map fusion. A pretrained VSR model \cite{yu2026sparkvsr} can explicitly encode these degradations while retaining multi-level spatiotemporal appearance cues. We therefore introduce Restoration-Guided Depth Distillation (RGDD), which injects its internal features into geometric decoding to complement the high-level relations learned in Stage~I with local boundaries, textures, and surface details.

Given $\mathbf{I}^{\mathrm{L}}$, the frozen VSR denoiser $N^{\mathrm{vsr}}$ (\emph{e.g.}, SparkVSR~\cite{yu2026sparkvsr}) produces a base restoration latent $Z_0$ and transformer features $\{F_b^{\mathrm{vsr}}\}_{b\in\mathcal{B}}$ from selected blocks $\mathcal{B}$, i.e., $(Z_0,\{F_b^{\mathrm{vsr}}\}_{b\in\mathcal{B}})=N^{\mathrm{vsr}}(\mathbf{I}^{\mathrm{L}})$. At the input of $D^{\mathrm{geo}}$, a zero-initialized Hidden Adapter (HA), $A_{\mathrm{geo}}$, resamples these features onto the geometry token grid and predicts a residual representation:
\begin{equation}
  P_2^{\mathrm{geo}} = P_1 + A_{\mathrm{geo}}\!\left(
      P_1,\{F_b^{\mathrm{vsr}}\}_{b\in\mathcal{B}}\right).
  \label{eq:s2_depth_fusion}
\end{equation}

The fused tokens $P_2^{\mathrm{geo}}$ pass through $D^{\mathrm{geo}}$, where layer-specific Decoder Adapters (DAs) further inject the corresponding restoration features at selected transformer blocks, producing the geometric representation $H^{\mathrm{geo}}$. The camera, point, and confidence heads then operate on this representation. HA performs the initial cross-model fusion, whereas DAs progressively reinforce fine-grained appearance cues throughout geometric decoding. These complementary injection points allow the shared representation to retain the global camera relations from CQCD while recovering local scene structure. Both pretrained backbones remain frozen, and only HA and DAs are optimized.

To train RGDD, the frozen clean model $G_0$ provides depth and pose targets from the paired HQ sequence. Let $(\mathbf{C}_2^{\mathrm{L}},D_2^{\mathrm{L}})$ denote the pose and depth predicted from the degraded sequence, and $(\mathbf{C}_0^{\mathrm{H}},D_0^{\mathrm{H}})$ their clean-model counterparts. We optimize:
\begin{equation}
  \mathcal{L}_{\mathrm{pose}}^{\mathrm{II}}
    = \mathcal{L}_{\mathrm{rel}}(\mathbf{C}_2^{\mathrm{L}},\mathbf{C}_0^{\mathrm{H}}), \quad
  \mathcal{L}_{\mathrm{depth}}
    = \mathcal{D}_{\mathrm{depth}}(D_2^{\mathrm{L}},D_0^{\mathrm{H}}), \quad
  \mathcal{L}_{\mathrm{geo}}
    = \alpha_p\mathcal{L}_{\mathrm{pose}}^{\mathrm{II}}
     + \alpha_d\mathcal{L}_{\mathrm{depth}},
\label{eq:s2_loss}
\end{equation}
where $D=\mathbf{X}^{z}$ is the depth component of the local point map, and $\mathcal{D}_{\mathrm{depth}}$ is a scale-normalized smooth-$\ell_1$ distance. The depth term guides the injected restoration features toward fine-grained geometric recovery, while the relative-pose term prevents this adaptation from disrupting the camera relations established in Stage~I.

\subsection{Geometry-Guided Appearance Restoration}
\label{sec:method_s3}
The preceding stages recover camera motion and dense geometry from degraded inputs, but producing a colored 3D reconstruction also requires appearance that is consistent with the recovered surfaces. A standalone VSR model can produce cleaner frames, however, without geometric constraints, hence the boundaries and textures  may remain misaligned with the reconstructed geometry. We therefore introduce Geometry-Guided Appearance Restoration (GGAR). With the geometry pathway fixed, a lightweight Feedback Adapter (FA) uses the recovered geometric representation to refine the restoration latent, while dense confidence suppresses unreliable feedback.

The frozen VSR denoiser $N^{\mathrm{vsr}}$ provides the base latent $Z_0$, while the adapted geometry network, comprising $E_{\theta}^{\mathrm{geo}}$, $D^{\mathrm{geo}}$, HA, and DAs, produces the geometric representation $H^{\mathrm{geo}}$ and dense confidence logits $Q$.  After removing special tokens and reshaping $H^{\mathrm{geo}}$ onto its spatiotemporal grid, FA predicts a geometry-conditioned latent correction:
\begin{equation}
  \Delta Z = \mathcal{U}\!\left[
    W_2\,\phi\!\left(W_1\operatorname{LN}
    (H^{\mathrm{geo}})\right)\right],
  \label{eq:s3_residual}
\end{equation}
where $W_1$ and $W_2$ are learned projections, $\phi$ is a nonlinear activation, and $\mathcal{U}$ resamples the geometric feature grid to the spatiotemporal resolution of $Z_0$.

To account for spatially varying geometric reliability, we derive a confidence gate from $Q$. Let $\mathcal{A}$ denote the spatial alignment and temporal aggregation required to match the restoration latent. The feedback and restored output are computed as follows:
\begingroup\small
\begin{equation}
\begin{aligned}
  G = \mathcal{A}\!\left(\operatorname{\sigma}(Q)\right), \quad
  \widehat{Z} = Z_0 + G\odot\Delta Z, \quad
  \widehat{\mathbf{I}}^{\mathrm{H}}
    = D^{\mathrm{vsr}}(\widehat{Z}),
\end{aligned}
\label{eq:s3_gate}
\end{equation}
\endgroup
where $D^{\mathrm{vsr}}$ is the frozen VSR decoder, $\sigma$ is the sigmoid function and $G\in[0,1]$ is treated as a fixed reliability mask. Confident geometric regions permit stronger geometry-conditioned corrections, whereas uncertain regions remain closer to the original restoration prior. This feedback is applied before the VSR decoding process, and it requires neither recurrent refinement nor an additional geometry forward pass.

We optimize only FA using paired HQ frames. For each frame, the appearance objective combines the standard $\ell_1$ and LPIPS losses:
\begin{equation}
  \mathcal{L}_{\mathrm{rgb}} = \mathcal{L}_{1}\!\left(\widehat{I}^{\mathrm{H}}_t,I^{\mathrm{H}}_t\right) + \lambda_{\mathrm{lpips}}\mathcal{L}_{\mathrm{lpips}}\!\left(\widehat{I}^{\mathrm{H}}_t,I^{\mathrm{H}}_t\right).
\label{eq:s3_loss}
\end{equation}

FA is zero-initialized, preserving the pretrained restoration prior at the start of training (\appref{adapter_architectures}). By deriving appearance corrections from the geometric representation and modulating them with reconstruction confidence, GGAR couples the restored appearance with the recovered 3D structure to yield geometry-consistent colored reconstructions.

\section{Experiments}
\label{sec:experiments}

\begin{table}[!htbp]
  \centering
  \caption{Camera estimation under degraded inputs. D and FT denote direct inference and fine-tuning, respectively. Bold and underlined values denote the best and second-best results, respectively.}
  \label{tab:synthetic_camera}
  \small
  \setlength{\tabcolsep}{2pt}
  \resizebox{\linewidth}{!}{%
  \begin{tabular}{@{}lrrrrrrrrrrrr@{}}
    \toprule
    & \multicolumn{3}{c}{ScanNet (Seen)} & \multicolumn{3}{c}{KITTI} & \multicolumn{3}{c}{Sintel} & \multicolumn{3}{c}{TUM-dynamics} \\
    \cmidrule(lr){2-4}\cmidrule(lr){5-7}\cmidrule(lr){8-10}\cmidrule(lr){11-13}
    Method & ATE$\downarrow$ & RPE$_t\downarrow$ & RPE$_r\downarrow$
    & ATE$\downarrow$ & RPE$_t\downarrow$ & RPE$_r\downarrow$
    & ATE$\downarrow$ & RPE$_t\downarrow$ & RPE$_r\downarrow$
    & ATE$\downarrow$ & RPE$_t\downarrow$ & RPE$_r\downarrow$ \\
    \midrule
    Pi3 (D)          & 0.1911 & 0.0685 & 2.8992 & 1.7167 & 1.2471 & 0.4282 & 0.3753 & 0.1398 & 3.6540 & 0.0880 & 0.0537 & 1.4738 \\
    Pi3 (FT)         & 0.1066 & 0.0407 & 1.7769 & 1.0781 & 0.8910 & 0.4078 & \underline{0.3084} & 0.1342 & 1.8366 & \underline{0.0485} & 0.0391 & 0.8398 \\
    VGGT (D)         & 0.3014 & 0.1065 & 3.2764 & 6.1502 & 2.8869 & 2.3517 & 0.5318 & 0.2702 & 3.6812 & 0.1092 & 0.0702 & 3.0646 \\
    VGGT (FT)        & 0.1354 & 0.0565 & 2.0060 & 1.8579 & 0.9133 & 1.2411 & 0.3541 & 0.1796 & 3.3903 & 0.0530 & 0.0465 & 1.3737 \\
    CUT3R (D)        & 0.3079 & 0.0633 & 2.2263 & 6.8025 & 3.5799 & 1.1304 & 0.4031 & 0.1599 & 1.5856 & 0.1473 & 0.0496 & 1.6767 \\
    CUT3R (FT)       & 0.1581 & 0.0432 & 1.8527 & 2.5535 & 1.1937 & 1.0276 & 0.3041 & 0.1492 & 1.8507 & 0.0818 & 0.0376 & 0.9070 \\
    MapAnything (D)  & 0.2822 & 0.1205 & 3.2882 & 7.1596 & 4.3243 & 0.7826 & 0.4450 & 0.1400 & 2.1657 & 0.1141 & 0.0753 & 0.9721 \\
    MapAnything (FT) & 0.1269 & 0.0591 & 2.6746 & 2.3200 & 1.4184 & 0.9449 & 0.3609 & 0.1430 & 3.0148 & 0.0734 & 0.0497 & 1.1721 \\
    GARD (D)         & 0.1878 & 0.0780 & 3.1201 & 4.3985 & 2.5962 & 0.7116 & 0.4274 & 0.1919 & \underline{1.3125} & 0.1351 & 0.0622 & 1.6826 \\
    GARD (FT)        & 0.1341 & 0.0607 & 2.1017 & 5.3846 & 3.6077 & 0.8064 & 0.3479 & 0.1749 & 1.3358 & 0.1077 & 0.0548 & 1.1571 \\
    Rto3D (D)        & 0.0981 & 0.0403 & 1.3685 & 0.9299 & 0.9134 & \underline{0.3466} & 0.3168 & \underline{0.1104} & 1.9397 & 0.0547 & 0.0354 & 0.9220 \\
    Rto3D (FT)       & \underline{0.0693} & \underline{0.0271} & \underline{0.9971} & \underline{0.7024} & \underline{0.6895} & 0.3601 & 0.3399 & 0.1260 & 1.8747 & 0.0539 & \underline{0.0226} & \underline{0.6863} \\
    \midrule
    Robust3R     & \textbf{0.0573} & \textbf{0.0244} & \textbf{0.8205} & \textbf{0.6481} & \textbf{0.5400} & \textbf{0.3187} & \textbf{0.2770} & \textbf{0.1005} & \textbf{1.2993} & \textbf{0.0298} & \textbf{0.0191} & \textbf{0.5954} \\
    \bottomrule
  \end{tabular}}
\end{table}

\subsection{Experimental Setup}
\label{sec:experimental_setup}
\noindent\textbf{Implementation Details.} We implement Robust3R in PyTorch and train on eight NVIDIA H20 GPUs with 9-frame clips at $448\times336$ resolution. Each stage is optimized for 6,000 updates using AdamW with a weight decay of $10^{-5}$. In Stage~I, rank-8 LoRA modules ($\alpha=16$) are inserted into the query, key, value, and projection layers of the final 12 Pi3~\cite{wang2026pi} encoder blocks. We use a learning rate of $10^{-4}$, a global batch size of 24, and $(\lambda_h,\lambda_p)=(1,0.5)$. Stage~II trains HA and DAs with the same learning rate and batch size while freezing the geometry and SparkVSR~\cite{yu2026sparkvsr} backbones. Restoration features from blocks 14, 20, and 26 are fused at the geometry-token input and decoder layers 8, 20, and 32, with $(\alpha_p,\alpha_d)=(0.2,0.05)$. Stage~III optimizes only the zero-initialized FA using a peak learning rate of $5\times10^{-5}$, a global batch size of 144, and $\lambda_{\mathrm{lpips}}=0.02$.

\noindent\textbf{Datasets.} We train exclusively on ScanNet~\cite{dai2017scannet}, using 1,405/108 sequences for training/validation and a disjoint 100-sequence test split. Following Real-BasicVSR~\cite{chan2022investigating}, we synthesize LQ videos for ScanNet and evaluate zero-shot generalization on similarly degraded KITTI~\cite{geiger2013kitti}, Sintel~\cite{butler2012sintel}, and TUM-dynamics~\cite{sturm2012tum}. We further test real-world degradations on the paired LQ/HQ datasets: RealVSR~\cite{yang2021realvsr} and MVSR4$\times$~\cite{wang2023mvsr4x}. Since they lack camera and depth annotations, we use pretrained 3D models to predict 3D pseudo-labels from the HQ videos, against which we evaluate the LQ reconstructions. Detailed test splits and sampling protocols are provided in \appref{dataset_splits}.

\noindent\textbf{Evaluation Metrics.} Following Sturm \emph{et al.}~\cite{sturm2012tum}, we report ATE and translational/rotational RPE (RPE$_t$/RPE$_r$) after similarity alignment. Depth predictions are aligned by scale and shift and evaluated using AbsRel with RMSE or $\delta_{1.25}$~\cite{eigen2014depth} (\appref{alignment}). For real degradations, these metrics measure consistency with the HQ-derived pseudo-labels. Appearance quality is assessed using PSNR, SSIM~\cite{wang2004ssim}, FSIM~\cite{zhang2011fsim}, LPIPS~\cite{zhang2018lpips}, and NIQE~\cite{mittal2012niqe}; temporal consistency is measured by $\Delta$tLPIPS and RAFT-aligned~\cite{teed2020raft} Flow-L1 (\appref{temporal_metrics}). All reported metrics are averaged per sequence unless explicitly stated otherwise.

\begin{table}[!htbp]
  \centering
  \caption{Depth estimation under degraded inputs. D and FT denote direct inference and fine-tuning, respectively. Bold and underlined values denote the best and second-best results, respectively.}
  \label{tab:synthetic_depth}
  \small
  \setlength{\tabcolsep}{2pt}
  \begin{tabular*}{\linewidth}{@{\extracolsep{\fill}}lrrrrrrrr@{}}
    \toprule
    & \multicolumn{2}{c}{ScanNet (Seen)} & \multicolumn{2}{c}{KITTI} & \multicolumn{2}{c}{Sintel} & \multicolumn{2}{c}{TUM-dynamics} \\
    \cmidrule(lr){2-3}\cmidrule(lr){4-5}\cmidrule(lr){6-7}\cmidrule(lr){8-9}
    Method & AbsRel$\downarrow$ & $\delta_{1.25}\uparrow$
    & AbsRel$\downarrow$ & $\delta_{1.25}\uparrow$
    & AbsRel$\downarrow$ & $\delta_{1.25}\uparrow$
    & AbsRel$\downarrow$ & $\delta_{1.25}\uparrow$ \\
    \midrule
    Pi3 (D)           & 0.1836 & 0.7154 & 0.2046 & 0.6732 & 0.4607 & 0.5168 & 0.2755 & 0.5897 \\
    Pi3 (FT)          & 0.1064 & 0.8924 & 0.2369 & 0.5595 & 0.4806 & 0.4991 & 0.1821 & 0.7586 \\
    VGGT (D)          & 0.2871 & 0.5183 & 0.4034 & 0.3346 & 0.6255 & 0.4404 & 0.3236 & 0.5036 \\
    VGGT (FT)         & 0.1024 & 0.8889 & 0.2076 & 0.6511 & 0.4424 & 0.4877 & 0.1711 & 0.7664 \\
    CUT3R (D)         & 0.3857 & 0.4115 & 0.4251 & 0.2989 & 0.6373 & 0.4407 & 0.4220 & 0.4929 \\
    CUT3R (FT)        & 0.1760 & 0.8673 & 0.3749 & 0.3636 & 0.5523 & 0.4631 & 0.2324 & 0.7238 \\
    MapAnything (D)   & 0.2334 & 0.6107 & 0.4214 & 0.2951 & 0.5863 & 0.4365 & 0.2784 & 0.5754 \\
    MapAnything (FT)  & 0.1354 & 0.8790 & 0.2896 & 0.4705 & 0.4964 & 0.4709 & 0.2051 & 0.7611 \\
    GARD (D)          & 0.2148 & 0.6683 & 0.3801 & 0.3499 & 0.6257 & 0.4496 & 0.3000 & 0.5449 \\
    GARD (FT)         & 0.1965 & 0.7102 & 0.3377 & 0.3829 & 0.6261 & 0.4463 & 0.2556 & 0.6238 \\
    Rto3D (D)         & 0.1212 & 0.8464 & 0.2035 & 0.6818 & 0.4224 & \underline{0.5294} & 0.1725 & 0.7308 \\
    Rto3D (FT)        & \underline{0.0698} & \underline{0.9370} & \underline{0.1997} & \underline{0.7097} & \underline{0.4079} & 0.5238 & \underline{0.1617} & \underline{0.7963} \\
    \midrule
    Robust3R          & \textbf{0.0580} & \textbf{0.9428} & \textbf{0.1798} & \textbf{0.7226} & \textbf{0.3822} & \textbf{0.5668} & \textbf{0.1206} & \textbf{0.8427} \\
    \bottomrule
  \end{tabular*}
\end{table}

\subsection{Quantitative Results}
We compare Robust3R with Pi3~\cite{wang2026pi}, VGGT~\cite{wang2025vggt}, CUT3R~\cite{wang2025continuous}, MapAnything~\cite{keetha2026mapanything}, and the degradation-aware GARD~\cite{kim2026geometry}. D denotes inference with released pretrained models, while FT denotes adaptation on degraded ScanNet. Pi3, VGGT, CUT3R, and MapAnything are fine-tuned for 6,000 updates using ground-truth camera poses and depth, whereas GARD (FT) uses the same composite degradation pipeline. We also build Rto3D using a frozen SparkVSR~\cite{yu2026sparkvsr}: Rto3D (D) feeds restored inputs to pretrained Pi3, while Rto3D (FT) fine-tunes Pi3 on restored training inputs. ScanNet (Seen) denotes a seen domain with 100 test sequences disjoint from training, while other datasets are evaluated without target-domain adaptation.

\begin{figure}[!htbp]
    \centering
    \captionsetup{width=0.98\linewidth}
    \includegraphics[width=0.98\linewidth]{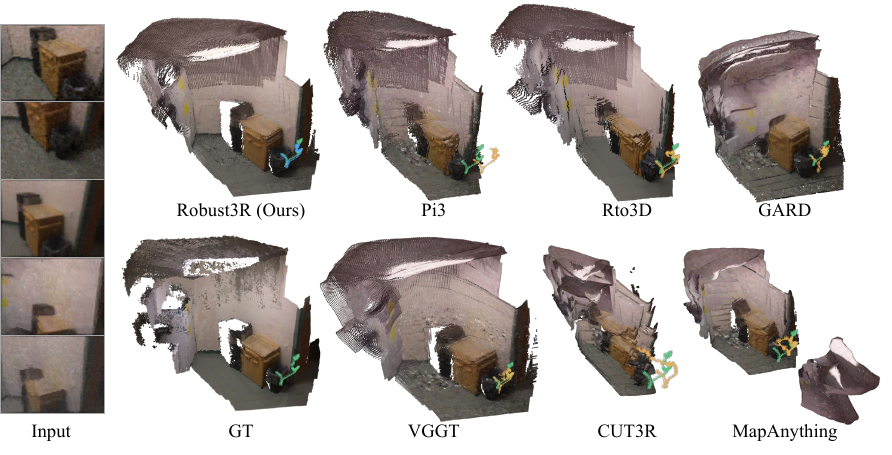}
    \caption{Qualitative comparison of 3D reconstruction on a degraded scene. All competing methods use their FT variants. Camera trajectories are shown for the GT (green), Robust3R (blue), and competing methods (orange). Please zoom in for a better view.}
  \label{fig:qualitative_geometry}
\end{figure}

\noindent\textbf{Geometry Estimation under Degraded Inputs.}
Tables~\ref{tab:synthetic_camera} and~\ref{tab:synthetic_depth} report camera and depth estimation after applying the composite degradation pipeline to each benchmark. Robust3R achieves the best result on all camera metrics and all depth metrics. On the seen ScanNet domain, it reduces ATE from 0.0693 to 0.0573 and AbsRel from 0.0698 to 0.0580 relative to the strongest FT baseline, corresponding to improvements of 17.3\% and 16.9\%, respectively. As illustrated by the degraded ScanNet scene in Fig.~\ref{fig:qualitative_geometry}, Robust3R also recovers a more complete room layout, clearer object structures, and a more accurate camera trajectory than the FT baselines (see \appref{scene_reconstruction} for scene-level metrics and \appref{failure_case} for a failure case). The gains transfer to KITTI, Sintel, and TUM-dynamics without target-domain adaptation. On TUM-dynamics, Robust3R reduces AbsRel from 0.1617 to 0.1206 and raises $\delta_{1.25}$ from 0.7963 to 0.8427 compared with Rto3D (FT). These results show that Robust3R generalizes beyond the training domain and consistently outperforms direct fine-tuning, restoration-based pre-processing, and GARD's degradation-aware joint prediction.

\begin{table}[!htbp]
  \centering
  \caption{Camera and depth estimation under real-world degradations using HQ pseudo-labels from Pi3 and VGGT. All baselines are fine-tuned. Reference scales and preprocessing differ, so we rank methods separately for each dataset and reference. Bold and underlined values indicate the best and second-best results, respectively.}
  \label{tab:real_geometry}
  \small
  \setlength{\tabcolsep}{2.6pt}
  \resizebox{\linewidth}{!}{%
  \begin{tabular}{@{}llrrrrr@{\hspace{10pt}}rrrrr@{}}
    \toprule
    & & \multicolumn{5}{c}{Pi3 reference} & \multicolumn{5}{c}{VGGT reference} \\
    \cmidrule(lr){3-7}\cmidrule(lr){8-12}
    Dataset & Method & ATE$\downarrow$ & RPE$_t\downarrow$ & RPE$_r\downarrow$ & AbsRel$\downarrow$ & RMSE$\downarrow$
    & ATE$\downarrow$ & RPE$_t\downarrow$ & RPE$_r\downarrow$ & AbsRel$\downarrow$ & RMSE$\downarrow$ \\
    \midrule
    \multirow{7}{*}{RealVSR}
      & Pi3          & 0.0029 & \textbf{0.0043} & 0.2203 & \underline{0.3501} & \underline{0.9803}
        & 0.0006 & \underline{0.0008} & 0.1914 & 0.2452 & 0.2451 \\
      & VGGT         & \underline{0.0028} & \underline{0.0044} & \underline{0.1841} & 0.7717 & 1.2907
        & \textbf{0.0004} & \textbf{0.0007} & \underline{0.1530} & 0.2426 & \underline{0.2232} \\
      & CUT3R        & \textbf{0.0027} & \textbf{0.0043} & 0.2583 & 0.7511 & 1.3651
        & \underline{0.0005} & \underline{0.0008} & 0.2348 & 0.2614 & 0.2408 \\
      & MapAnything  & \underline{0.0028} & \underline{0.0044} & 0.2613 & 0.5575 & 1.0979
        & 0.0006 & \underline{0.0008} & 0.2329 & 0.2617 & 0.2514 \\
      & GARD         & 0.0029 & 0.0045 & 0.2747 & 0.6853 & 1.2602
        & 0.0006 & \underline{0.0008} & 0.2486 & 0.2856 & 0.3107 \\
      & Rto3D        & \underline{0.0028} & \textbf{0.0043} & 0.2222 & 0.5129 & 1.1246
        & \underline{0.0005} & \underline{0.0008} & 0.1900 & \underline{0.2419} & 0.2455 \\
      \cmidrule(lr){2-12}
      & Robust3R     & \underline{0.0028} & \textbf{0.0043} & \textbf{0.1816} & \textbf{0.3124} & \textbf{0.9130}
        & \underline{0.0005} & \textbf{0.0007} & \textbf{0.1455} & \textbf{0.2408} & \textbf{0.2230} \\
    \midrule
    \multirow{7}{*}{MVSR4$\times$}
      & Pi3          & 0.0028 & \underline{0.0038} & 0.2203 & \underline{0.1955} & 0.3050
        & \underline{0.0009} & 0.0012 & 0.2236 & 0.1533 & 0.1688 \\
      & VGGT         & 0.0034 & 0.0043 & 0.2576 & 0.2450 & 0.3344
        & 0.0014 & 0.0018 & 0.2427 & 0.2146 & 0.1977 \\
      & CUT3R        & \underline{0.0027} & \textbf{0.0036} & 0.2474 & 0.2625 & 0.3788
        & 0.0012 & \underline{0.0011} & 0.2349 & 0.2498 & 0.2427 \\
      & MapAnything  & 0.0029 & 0.0040 & 0.2088 & 0.1963 & \underline{0.2855}
        & 0.0010 & 0.0014 & 0.1968 & \underline{0.1519} & 0.1731 \\
      & GARD         & 0.0030 & 0.0049 & 0.2634 & 0.2350 & 0.3293
        & 0.0012 & 0.0014 & 0.2500 & 0.2220 & 0.2110 \\
      & Rto3D        & \underline{0.0027} & \underline{0.0038} & \underline{0.1593} & 0.1985 & 0.2879
        & 0.0010 & \underline{0.0011} & \underline{0.1589} & 0.1667 & \underline{0.1636} \\
      \cmidrule(lr){2-12}
      & Robust3R     & \textbf{0.0026} & \textbf{0.0036} & \textbf{0.1548} & \textbf{0.1849} & \textbf{0.2729}
        & \textbf{0.0008} & \textbf{0.0010} & \textbf{0.1546} & \textbf{0.1081} & \textbf{0.1194} \\
    \bottomrule
  \end{tabular}}
\end{table}

\begin{table}[!htbp]
  \centering
  \caption{Camera and depth estimation on HQ inputs. D and FT denote direct inference and fine-tuning, respectively. Bold and underlined values denote the best and second-best results, respectively.}
  \label{tab:hq_geometry}
  \small
  \setlength{\tabcolsep}{2pt}
  \resizebox{\linewidth}{!}{%
  \begin{tabular}{@{}lrrrrrrrrrrrrrrr@{}}
    \toprule
    & \multicolumn{5}{c}{ScanNet} & \multicolumn{5}{c}{KITTI} & \multicolumn{5}{c}{Sintel} \\
    \cmidrule(lr){2-6}\cmidrule(lr){7-11}\cmidrule(lr){12-16}
    Method & ATE$\downarrow$ & RPE$_t\downarrow$ & RPE$_r\downarrow$ & AbsRel$\downarrow$ & $\delta_{1.25}\uparrow$
    & ATE$\downarrow$ & RPE$_t\downarrow$ & RPE$_r\downarrow$ & AbsRel$\downarrow$ & $\delta_{1.25}\uparrow$
    & ATE$\downarrow$ & RPE$_t\downarrow$ & RPE$_r\downarrow$ & AbsRel$\downarrow$ & $\delta_{1.25}\uparrow$ \\
    \midrule
    Pi3 (D)          & \underline{0.0316} & \underline{0.0135} & \textbf{0.3636} & \textbf{0.0181} & \underline{0.9930} & 0.5060 & 0.2992 & \textbf{0.1102} & \textbf{0.0645} & \textbf{0.9676} & \textbf{0.0938} & \underline{0.0523} & \underline{0.2952} & 0.2328 & \textbf{0.7092} \\
    Pi3 (FT)         & 0.0372 & 0.0136 & 0.3993 & 0.0231 & \textbf{0.9932} & 0.4569 & 0.2665 & 0.1934 & 0.1039 & 0.8877 & 0.1292 & 0.0624 & 0.4471 & \underline{0.2287} & 0.6466 \\
    VGGT (D)         & 0.0398 & 0.0170 & 0.4075 & 0.0257 & 0.9874 & 0.4172 & \underline{0.2306} & 0.1954 & 0.1041 & 0.9051 & 0.1785 & 0.0812 & 0.6464 & 0.2752 & 0.6595 \\
    VGGT (FT)        & 0.0419 & 0.0164 & 0.4255 & 0.0226 & \underline{0.9930} & \underline{0.4031} & 0.2844 & 0.2158 & 0.1113 & 0.8680 & 0.1558 & \underline{0.0527} & 0.7306 & 0.2617 & 0.6405 \\
    CUT3R (D)        & 0.0949 & 0.0239 & 0.6178 & 0.0579 & 0.9660 & 1.1770 & 0.5711 & 0.3152 & 0.1486 & 0.7931 & 0.3159 & 0.0844 & 1.0605 & 0.6096 & 0.5110 \\
    CUT3R (FT)       & 0.1352 & 0.0205 & 0.6801 & 0.0659 & 0.9592 & 2.0783 & 0.5992 & 0.3557 & 0.2042 & 0.6156 & 0.2384 & 0.0693 & 1.5959 & 0.4873 & 0.5028 \\
    MapAnything (D)  & 0.0702 & 0.0300 & 0.8980 & 0.0445 & 0.9831 & 1.5784 & 0.8947 & 0.3086 & 0.5041 & 0.2708 & 0.1941 & 0.0897 & 0.8113 & 0.3476 & 0.6703 \\
    MapAnything (FT) & 0.0573 & 0.0229 & 0.6830 & 0.0418 & 0.9821 & 0.9851 & 0.6418 & 0.4070 & 0.1687 & 0.7477 & 0.1946 & 0.0812 & 0.9621 & 0.3112 & 0.6676 \\
    GARD (D)         & 0.0410 & 0.0209 & 0.5875 & 0.0626 & 0.9447 & 0.4162 & 0.2903 & 0.3877 & 0.1195 & 0.8572 & 0.1750 & 0.0877 & 0.7161 & 0.2895 & 0.6050 \\
    GARD (FT)        & 0.0419 & 0.0244 & 0.8099 & 0.0612 & 0.9551 & 0.5823 & 0.5034 & 0.4381 & 0.2341 & 0.8124 & 0.2543 & 0.1131 & 0.8155 & 0.3618 & 0.5671 \\
    Rto3D (D)        & 0.0350 & 0.0158 & 0.4014 & 0.0218 & 0.9907 & 0.4847 & 0.2970 & 0.1966 & 0.0977 & 0.9126 & 0.1430 & 0.0698 & 0.5033 & 0.2755 & 0.6664 \\
    Rto3D (FT)       & 0.0361 & 0.0141 & 0.4074 & 0.0229 & 0.9923 & 0.5171 & 0.3214 & 0.2277 & 0.1059 & 0.8807 & 0.1323 & \underline{0.0523} & 0.5575 & 0.2539 & 0.6811 \\
    \midrule
    Robust3R     & \textbf{0.0308} & \textbf{0.0131} & \underline{0.3644} & \underline{0.0189} & \underline{0.9930} & \textbf{0.3471} & \textbf{0.1809} & \underline{0.1155} & \underline{0.0678} & \underline{0.9637} & \underline{0.1154} & \textbf{0.0421} & \textbf{0.2938} & \textbf{0.1979} & \underline{0.6973} \\
    \bottomrule
  \end{tabular}}
\end{table}

\noindent\textbf{Geometry Estimation under Real-world Degradations.}
Table~\ref{tab:real_geometry} compares reconstructions from degraded RealVSR and MVSR4$\times$ videos against pseudo-labels generated by Pi3 and VGGT from the paired HQ videos. Since the two reference models use different scales and preprocessing, we compare methods within each reference. We report AbsRel and RMSE to measure depth consistency. \appref{multi_reference} provides the full results for all four references, including threshold-based $\delta$ scores. With either Pi3 or VGGT as the reference, Robust3R ranks first or ties for first on all five metrics on MVSR4$\times$. On RealVSR, it achieves the lowest rotational RPE, AbsRel, and RMSE with both references, ties for the lowest translational RPE, and ranks second in ATE (see \appref{unseen_real_degradations} for real blur and clutter).

\begin{table}[!htbp]
  \centering
  \caption{Appearance restoration under degraded inputs. Bold values denote the best results.}
  \label{tab:real_rgb}
  \small
  \setlength{\tabcolsep}{5pt}
  \begin{tabular}{@{}llccccccc@{}}
    \toprule
    & & \multicolumn{4}{c}{Full-reference} & \multicolumn{2}{c}{Temporal} & \multicolumn{1}{c}{No-reference} \\
    \cmidrule(lr){3-6}\cmidrule(lr){7-8}\cmidrule(lr){9-9}
    Dataset & Method & PSNR$\uparrow$ & SSIM$\uparrow$ & FSIM$\uparrow$ & LPIPS$\downarrow$
    & Flow-L1$\downarrow$ & $\Delta$tLPIPS$\downarrow$ & NIQE$\downarrow$ \\
    \midrule
    \multirow{3}{*}{ScanNet}
      & GARD & 12.9419 & 0.6215 & 0.7233 & 0.4935 & 0.02782 & 0.04691 & 9.2703 \\
      & SparkVSR & 21.3483 & 0.7517 & 0.7584 & 0.4094 & 0.02705 & 0.04159 & 9.4128 \\
      \cmidrule(lr){2-9}
      & Robust3R & \textbf{22.3980} & \textbf{0.7608} & \textbf{0.7801} & \textbf{0.3829} & \textbf{0.02640} & \textbf{0.03967} & \textbf{7.3575} \\
    \midrule
    \multirow{3}{*}{RealVSR}
      & GARD & 14.4503 & 0.4885 & 0.6936 & 0.3733 & 0.04341 & 0.01983 & 7.8277 \\
      & SparkVSR & 19.2494 & 0.6009 & 0.7919 & 0.2236 & 0.04480 & 0.01407 & 7.5095 \\
      \cmidrule(lr){2-9}
      & Robust3R & \textbf{19.4093} & \textbf{0.6147} & \textbf{0.7943} & \textbf{0.2132} & \textbf{0.04191} & \textbf{0.01334} & \textbf{7.1922} \\
    \midrule
    \multirow{3}{*}{MVSR4$\times$}
      & GARD & 15.2439 & 0.5816 & 0.6666 & 0.5140 & 0.01729 & 0.03201 & 8.9381 \\
      & SparkVSR & 22.7918 & 0.7370 & 0.7935 & \textbf{0.2375} & 0.01287 & 0.01178 & 9.1438 \\
      \cmidrule(lr){2-9}
      & Robust3R & \textbf{22.8663} & \textbf{0.7438} & \textbf{0.7940} & 0.2523 & \textbf{0.01220} & \textbf{0.01175} & \textbf{8.6505} \\
    \bottomrule
  \end{tabular}
\end{table}

\noindent\textbf{Performance on HQ Inputs.}
Table~\ref{tab:hq_geometry} evaluates the same checkpoints on clean videos without further adaptation or selection (see \appref{qualitative} for extended results). Robust3R remains comparable to pretrained Pi3 across all datasets, surpassing it on seven metrics: ScanNet ATE and RPE$_t$, KITTI ATE and RPE$_t$, and Sintel RPE$_t$, RPE$_r$, and AbsRel; it ranks second on the rest. Conventional FT instead often degrades HQ performance, especially on unseen KITTI and Sintel, while GARD (FT) under-performs Pi3 (D) on every metric. Thus, our parameter-efficient adaptation improves degradation robustness while preserving the pretrained geometry model's clean-input capability.

\begin{figure}[!htbp]
    \centering
    \captionsetup{width=0.98\linewidth}
    \includegraphics[width=0.98\linewidth]{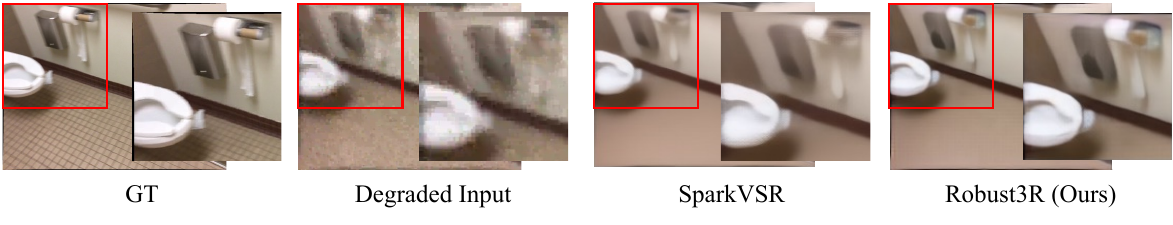}
    \caption{Qualitative comparison of appearance restoration on degraded videos. Please zoom in for a better view.}
  \label{fig:qualitative_rgb}
\end{figure}

\begin{samepage}
\noindent\textbf{Geometry-guided Appearance Restoration.}
Table~\ref{tab:real_rgb} compares Robust3R with the frozen SparkVSR backbone on ScanNet and two real-world degradation datasets, isolating the effect of GGAR in Stage~III. Since GARD also predicts a restored appearance sequence, we additionally compare its output after fine-tuning with the same composite degradation pipeline. Robust3R improves nearly all reported metrics on all three datasets over SparkVSR and outperforms GARD on every metric on both benchmarks. The gains cover spatial fidelity, temporal consistency, and no-reference perceptual quality, verifying that the recovered geometry guides video restoration toward temporally stable and geometrically consistent appearance. Fig.~\ref{fig:qualitative_rgb} shows qualitative results.
\par\end{samepage}

\subsection{Ablation Studies}
We ablate the three design choices of Robust3R, including the hierarchical distillation stages, the role of pose supervision in Stage~II, and confidence gating in Stage~III. The appendix provides finer-grained studies, including the CQCD objectives and LoRA configuration (\appref{cqcd_ablation}), the HA/DA components and fusion locations in RGDD, and sensitivity to individual loss weights (\appref{rgdd_ablation}), as well as additional experimental results, visualizations, and analyses.

\begin{table}[!htbp]
  \centering
  \caption{Ablation of the hierarchical distillation stages on degraded ScanNet. Bold values denote the best results.}
  \label{tab:ablation_progressive}
  \small
  \setlength{\tabcolsep}{5pt}
  \begin{tabular}{@{}cccccccc@{}}
    \toprule
    CQCD & RGDD & Optimization & ATE$\downarrow$ & RPE$_t\downarrow$ & RPE$_r\downarrow$ & AbsRel$\downarrow$ & $\delta_{1.25}\uparrow$ \\
    \midrule
     &  & Direct & 0.0879 & 0.0377 & 1.4254 & 0.0791 & 0.9008 \\
    \checkmark &  & Single & 0.0580 & 0.0260 & 0.8318 & 0.0611 & 0.9375 \\
     & \checkmark & Single & 0.0724 & 0.0267 & 1.0994 & 0.0776 & 0.9145 \\
    \midrule
    \checkmark & \checkmark & Sequential & \textbf{0.0573} & \textbf{0.0244} & \textbf{0.8205} & \textbf{0.0580} & \textbf{0.9428} \\
    \checkmark & \checkmark & Joint & 0.0598 & 0.0253 & 0.9478 & 0.0599 & 0.9338 \\
    \bottomrule
  \end{tabular}
\end{table}

\noindent\textbf{Effectiveness of Hierarchical Distillation.}
Table~\ref{tab:ablation_progressive} compares the stages and schedules on degraded ScanNet. The first row directly distills pose and depth from the HQ teacher without CQCD or VSR features. All variants share the same initialization; sequential and joint training use equal budgets (\appref{direct_distillation}). CQCD and RGDD each improve all metrics over this direct baseline, with CQCD yielding stronger gains. Sequentially adding RGDD improves every metric and outperforms joint training. This supports our hierarchy, where camera-level alignment establishes reliable cross-view relations before restoration-guided depth refinement.

\begin{samepage}
\noindent\textbf{Effectiveness of Pose Supervision in RGDD.}
Table~\ref{tab:ablation_pose_supervision} examines the role of pose supervision when training the adapters in shared decoder in Stage~II. Depth-only supervision improves dense geometry but degrades all camera metrics relative to CQCD in Stage~I. Adding pose supervision prevents this regression and yields the strongest camera estimation while retaining the geometric improvement over Stage~I. This comparison validates our use of relative-pose supervision to preserve the camera consistency learned by CQCD during restoration-guided depth distillation.
\par\end{samepage}

\begin{table}[!htbp]
  \centering
  \caption{Ablation of camera supervision in Stage~II on degraded ScanNet. Bold values denote the best results.}
  \label{tab:ablation_pose_supervision}
  \small
  \setlength{\tabcolsep}{5pt}
  \begin{tabular}{@{}lccccc@{}}
    \toprule
    Configuration & ATE$\downarrow$ & RPE$_t\downarrow$ & RPE$_r\downarrow$ & AbsRel$\downarrow$ & $\delta_{1.25}\uparrow$ \\
    \midrule
    CQCD (baseline) & 0.0580 & 0.0260 & 0.8318 & 0.0611 & 0.9375 \\
    RGDD w/o $\mathcal{L}_{\mathrm{pose}}^{\mathrm{II}}$ & 0.0603 & 0.0272 & 0.9004 & \textbf{0.0567} & \textbf{0.9555} \\
    RGDD (Stage~II) & \textbf{0.0573} & \textbf{0.0244} & \textbf{0.8205} & 0.0580 & 0.9428 \\
    \bottomrule
  \end{tabular}
\end{table}

\begin{table}[!htbp]
  \centering
  \caption{Ablation of confidence gating in Stage~III on RealVSR. Bold values denote the best results.}
  \label{tab:ablation_confidence_gate}
  \small
  \setlength{\tabcolsep}{5pt}
  \begin{tabular}{@{}lccccc@{}}
    \toprule
    Configuration & PSNR$\uparrow$ & SSIM$\uparrow$ & LPIPS$\downarrow$ & $\Delta$tLPIPS$\downarrow$ & NIQE$\downarrow$ \\
    \midrule
    SparkVSR (baseline) & 19.2494 & 0.6009 & 0.2236 & 0.01407 & 7.5095 \\
    GGAR w/o gating & 19.2932 & 0.6085 & 0.2164 & 0.01381 & \textbf{6.9969}  \\
    GGAR (Stage~III) & \textbf{19.4093} & \textbf{0.6147} & \textbf{0.2132} & \textbf{0.01334} & 7.1922 \\
    \bottomrule
  \end{tabular}
\end{table}

\noindent\textbf{Effectiveness of Confidence Gating in GGAR.}
Table~\ref{tab:ablation_confidence_gate} evaluates GGAR and its confidence gating on RealVSR (see \appref{ggar_ablation} for additional ablations). GGAR without confidence gating improves appearance fidelity and temporal consistency over the restoration baseline, confirming that the recovered geometry provides useful guidance for video restoration. The full GGAR further improves the full-reference and temporal metrics by suppressing unreliable geometric cues, supporting its design for producing geometry-consistent restored appearances (see \appref{fixed_geometry_reprojection} for reprojection results).

\section{Conclusion}
We present Robust3R, a robust feed-forward 3D reconstruction framework for degraded videos. Through Cross-Quality Camera Distillation, Restoration-Guided Depth Distillation, and Geometry-Guided Appearance Restoration, Robust3R integrates frozen geometry and restoration models, enabling restoration priors to improve geometric estimation and recovered geometry to guide appearance restoration. Trained with lightweight adapters without ground-truth poses or depth, Robust3R predicts camera motion, dense geometry, and restored video in a single forward pass. Experiments on synthetic and real-world degradations demonstrate robust reconstruction across degradation levels and unseen domains, while preserving performance on clean inputs, which highlights the effectiveness of bidirectional restoration-geometry interaction.

\noindent\textbf{Limitations}.
Robust3R remains challenged by severe corruptions that irreversibly destroy geometric information. Moreover, the lack of ground-truth poses and geometry in real-world videos necessitates evaluation against potentially inaccurate HQ-derived pseudo-labels. Future work will explore improved recovery under extreme degradations.

%==========================================================================
% Acknowledgements
%==========================================================================
% \section*{\textcolor{polyured}{$\blacksquare$}\,Acknowledgements}

%==========================================================================
% Bibliography
%==========================================================================
{\small
\bibliography{ref}
}

\appendix

\clearpage
\setcounter{table}{0}
\setcounter{equation}{0}
\setcounter{figure}{0}
\renewcommand{\thetable}{\thesection.\arabic{table}}
\renewcommand{\theequation}{\thesection.\arabic{equation}}
\renewcommand{\thefigure}{\thesection.\arabic{figure}}
\begin{center}
    {\LARGE\bfseries Appendix}
\end{center}

\noindent In this supplementary file, we provide additional details and analyses of Robust3R, organized as follows:
\begin{itemize}[label=\textbullet,leftmargin=1em,itemsep=0pt,topsep=3pt,parsep=0pt]
  \item \textbf{Appendix~\ref{sec:supp_implementation}} defines the distillation losses and describes the adapter architectures.
  \item \textbf{Appendix~\ref{sec:supp_protocols}} details the dataset splits, sampling, geometry alignment, and temporal metrics.
  \item \textbf{Appendix~\ref{sec:supp_real_generalization}} evaluates real-world degradations with multiple geometry references and generalizes to real blur and clutter.
  \item \textbf{Appendix~\ref{sec:supp_fine_ablation}} compares direct and hierarchical distillation and ablates the components of CQCD, RGDD, and GGAR.
  \item \textbf{Appendix~\ref{sec:supp_additional_analysis}} covers scene-level reconstruction, cross-view appearance consistency, failure case and efficiency analysis.
  \item \textbf{Appendix~\ref{sec:supp_qualitative}} expands the LQ and HQ camera and depth comparisons with Stage~I results, additional depth metrics, and HQ camera and depth results on TUM-dynamics.
  \item In addition, we provide a \textbf{demo video} that qualitatively illustrates Robust3R's robustness through consistent 3D reconstructions from paired HQ and LQ inputs, and its generalization to real-world degradations collected under unconstrained in-the-wild capture conditions.
\end{itemize}
% Keep PDF equation destinations distinct after the appendix counter reset.
\renewcommand*{\theHequation}{appendix.\thesection.\arabic{equation}}
\section{Additional Implementation Details}
\label{sec:supp_implementation}

\subsection{Distillation Objectives}
\label{sec:supp_distillation_objectives}

\noindent\textbf{Relative-pose loss.}
This loss expands the $\mathcal{L}_{\mathrm{rel}}$ term used for $\mathcal{L}_{\mathrm{pose}}$ in Eq.~\eqref{eq:s1_alignment} and $\mathcal{L}_{\mathrm{pose}}^{\mathrm{II}}$ in Eq.~\eqref{eq:s2_loss}. For a camera pair $(i,j)$, we form the relative transformations $\mathbf{T}_{ij}^{q}=(\mathbf{C}_{i}^{q})^{-1}\mathbf{C}_{j}^{q}$, where $q\in\{\mathrm{L},\mathrm{H}\}$ denotes the degraded student and clean teacher, respectively. The rotational distance is the geodesic angle:
\begin{equation}
\begin{aligned}
 d_R(\mathbf{R}^{\mathrm{L}},\mathbf{R}^{\mathrm{H}})
 &=\cos^{-1}\!\Bigl(\operatorname{clip}\!\Bigl( \frac{\operatorname{tr}\!\left(\mathbf{R}^{\mathrm{L}}
 (\mathbf{R}^{\mathrm{H}})^\top\right)-1}{2},-1,1\Bigr)\Bigr).
\end{aligned}
\end{equation}
We normalize translation by the mean teacher displacement $s=|\mathcal{P}|^{-1}\sum_{(i,j)\in\mathcal{P}}\|\mathbf{t}_{ij}^{\mathrm{H}}\|_2$.

Let $W=\sum_{(i,j)\in\mathcal{P}}w_{ij}$, we define:
\begin{equation}
 \mathcal{L}_{\mathrm{pose}}
 =\frac{1}{W}\sum_{(i,j)\in\mathcal{P}}w_{ij}\Bigl[ d_R(\mathbf{R}_{ij}^{\mathrm{L}},\mathbf{R}_{ij}^{\mathrm{H}})  +\frac{1}{3}\sum_{k=1}^{3}\rho_{0.1}\!\left(
 \frac{t_{ij,k}^{\mathrm{L}}-t_{ij,k}^{\mathrm{H}}}{s}\right)
 \Bigr],
\end{equation}
where $\rho_{\beta}$ is smooth-$\ell_1$ with transition $\beta$, $\mathcal{P}$ contains all frame pairs, and $w_{ij}=2$ for adjacent pairs and $1$ otherwise. The loss is averaged over the batch.

\noindent\textbf{Scale-normalized depth loss.}
This loss expands $\mathcal{D}_{\mathrm{depth}}$ in Eq.~\eqref{eq:s2_loss}, with $D^{\mathrm{L}}=D_2^{\mathrm{L}}$ and $D^{\mathrm{H}}=D_0^{\mathrm{H}}$. Let $m_t$ be the mean clean-teacher depth in frame $t$. The Stage~II depth objective is defined as:
\begin{equation}
 \mathcal{D}_{\mathrm{depth}}(D^{\mathrm{L}},D^{\mathrm{H}})
 =\frac{1}{M}\sum_t\sum_{p\in\Omega_t}\rho_{0.05}\!\left(
 \frac{D_{t,p}^{\mathrm{L}}-D_{t,p}^{\mathrm{H}}}{m_t}\right), \qquad
  m_t=\frac{1}{|\Omega_t|}
 \sum_{p\in\Omega_t}D_{t,p}^{\mathrm{H}},
\end{equation}
where $\Omega_t$ contains valid depth pixels in frame $t$ and $M=\sum_t|\Omega_t|$ is their total count. This normalization removes the teacher's per-frame depth magnitude without introducing dataset-specific depth annotations.

\subsection{Adapter Architectures}
\label{sec:supp_adapter_architectures}

\noindent\textbf{Hidden and decoder adapters.}
Stage~II uses SparkVSR~\cite{yu2026sparkvsr} transformer features from blocks 14, 20, and 26. Their learned weighted combination is trilinearly resampled to the Pi3~\cite{wang2026pi} token grid. HA maps the 3,072-D restoration feature to 512 dimensions, concatenates it with the 1,024-D geometry token, and predicts a 1,024-D residual through a 512-D GELU bottleneck. Three independent DAs are inserted at Pi3 decoder blocks 8, 20, and 32. Each DA maps the restoration feature to 512 dimensions, concatenates it with the 1,024-D decoder token, and uses a 256-D GELU bottleneck to predict the residual. Their output projections are initialized to zero. HA contains approximately 3.16M trainable parameters and the three DAs contain 4.76M in total; including the three shared feature-fusion weights, Stage~II trains 7,913,987 parameters (7.91M). Both pretrained backbones remain frozen.

\noindent\textbf{Feedback adapter.}
FA applies layer normalization and a $2048\!\rightarrow\!256\!\rightarrow\!16$ GELU MLP to the point-decoder features, followed by trilinear interpolation to the VSR latent grid. Its final projection is zero-initialized, so the initial output exactly matches the frozen VSR backbone. FA contains 532,752 trainable parameters.

\noindent\textbf{Confidence alignment and gradient flow.}
$Q$ denotes the dense confidence logits predicted by the frozen Pi3 confidence head. We first apply a sigmoid, exclude padded image regions, and area-resample the confidence map to the spatial VSR latent resolution. To match SparkVSR's temporal compression, the first latent uses the first video frame and each subsequent latent pools the next four valid frames; bins containing only repeated padding receive zero confidence. This operation is the alignment and aggregation operator $\mathcal{A}$ in the main paper. Both $Q$ and the resulting gate are detached, so restoration losses update only FA and do not alter the geometry pathway.

\section{Additional Dataset and Evaluation Details}
\label{sec:supp_protocols}

\subsection{Dataset Splits and Sampling}
\label{sec:supp_dataset_splits}

The ScanNet~\cite{dai2017scannet} split follows the pretrained Pi3 protocol. It contains 1,405 training sequences from scene indices 0--660, 108 validation sequences from indices 661--706, and 100 held-out test sequences from indices 707--806. All scans sharing the same physical-scene index remain in one partition, so the three subsets are physically disjoint. Training uses 9-frame clips, whereas ScanNet pose evaluation uses each test sequence's fixed 90 frames.

For cross-dataset evaluation, KITTI~\cite{geiger2013kitti} pose contains 720 contiguous 32-frame windows from 11 odometry sequences; scores are first averaged within each drive and then across drives. Its depth benchmark contains 1,000 images. Sintel~\cite{butler2012sintel} contains 14 pose sequences and 23 depth sequences, and TUM-dynamics~\cite{sturm2012tum} contains eight 90-frame sequences. RealVSR~\cite{yang2021realvsr} and MVSR4$\times$~\cite{wang2023mvsr4x} contain 50 and 15 paired clips, respectively. Their geometry evaluation uses 9-frame windows with stride eight and includes the final tail window. RPE is computed between adjacent sampled frames.

Depth evaluation retains pixels with finite positive reference depth and finite prediction. Sequence-level depth scores are weighted by the number of valid pixels, while pose scores weight sequences equally.

\subsection{Geometry Alignment and Units}
\label{sec:supp_alignment}

Camera trajectories receive one Sim(3)~\cite{sim3} alignment per evaluated sequence or window. ATE and RPE$_t$ are reported in meters for datasets with metric ground truth, and RPE$_r$ is reported in degrees. For RealVSR and MVSR4$\times$, each frozen pretrained 3D model reconstructs the paired HQ video and defines its own pseudo-reference coordinate system; translation and depth errors are therefore in arbitrary reference-model units rather than metric units. Table~\ref{tab:real_geometry} reports results using pseudo-labels from Pi3 and VGGT. We compare method rankings within each reference source rather than raw errors across sources.

For synthetic degradation benchmarks, we optimize a single scale
and shift per sequence using Adam to minimize the sum of absolute
depth residuals. For RealVSR and MVSR4$\times$, we estimate the
scale and shift independently for each nine-frame window via
least-squares alignment to the corresponding HQ-derived pseudo-depth.
The same aligned predictions are used to compute AbsRel, RMSE,
and all threshold accuracy metrics.

\subsection{Temporal Appearance Metrics}
\label{sec:supp_temporal_metrics}

For adjacent frames, let $d_t(I)=\mathrm{LPIPS}(I_t,I_{t+1})$. Temporal LPIPS~\cite{zhang2018lpips} change is:
\begin{equation}
 \Delta\mathrm{tLPIPS}_t
 =\left|d_t(\widehat{I})-d_t(I^{\mathrm{H}})\right|.
\end{equation}
Flow-L1 uses RAFT-Large~\cite{teed2020raft} with the C-T-SKHT-V2 weights to estimate forward and backward flow from the HQ reference frames only. Let $f_t=f_{t\rightarrow t+1}$, $b_t=f_{t+1\rightarrow t}$, and $\bar b_t=\mathcal{W}(b_t,f_t)$. We retain in-bound pixels that pass the forward--backward consistency test
\begin{equation}
 \|f_t+\bar b_t\|_2^2
 <0.01\left(\|f_t\|_2^2+\|\bar b_t\|_2^2\right)+0.5.
\end{equation}
Using this mask $M_t$ and the temporal residual $r_t(I)=I_t-\mathcal{W}(I_{t+1},f_t)$, Flow-L1 compares restoration and reference residuals under the same HQ-derived flow:
\begin{equation}
 \mathrm{Flow\mbox{-}L1}_t=
 \frac{1}{|M_t|}\left\|M_t\odot
 \left[r_t(\widehat{I})-r_t(I^{\mathrm{H}})\right]\right\|_1.
\end{equation}
Both temporal metrics are averaged over valid adjacent-frame pairs.

\section{Generalization to Real-World Degradations}
\label{sec:supp_real_generalization}

\subsection{Evaluation on Real Degradations}
\label{sec:supp_multi_reference}

RealVSR and MVSR4$\times$ lack geometric ground truth, so we reconstruct their paired HQ clips with frozen Pi3, VGGT~\cite{wang2025vggt}, CUT3R~\cite{wang2025continuous}, and MapAnything~\cite{keetha2026mapanything} as pseudo-references. Seven methods receive the same LQ clips (50 RealVSR and 15 MVSR4$\times$ sequences); Rto3D-FT uses SparkVSR-restored LQ. We average scores within sequences and then across sequences. The Pi3 results use the original evaluation protocol. For VGGT, CUT3R, and MapAnything, we independently letterbox HQ and LQ images to $336\times448$. Scores measure consistency with each reference and should be compared only within its block, not across reference sources or preprocessing protocols. GARD~\cite{kim2026geometry} is included as an exploratory baseline.

For valid depth pixels $\Omega$, the threshold accuracy at $\tau\in\{1.05,1.15,1.25\}$ is:
\begin{equation}
\delta_\tau = \frac{1}{|\Omega|}\sum_{p\in\Omega}\mathbf{1}[e_p<\tau], \qquad
  e_p = \max\!\left(\frac{\widetilde D_p}{D_p^{\mathrm{ref}}},
\frac{D_p^{\mathrm{ref}}}{\widetilde D_p}\right).
\end{equation}
Here, $\widetilde D$ is the window-aligned prediction and $D^{\mathrm{ref}}$ is HQ-derived pseudo-depth. The thresholds correspond to roughly 5\%, 15\%, and 25\% relative-error tolerances. Because $\delta_\tau$ binarizes pixel errors, small reference-dependent differences near a threshold can change its score sharply. We reported the AbsRel and the continuous RMSE in the main paper. In the supplementary tables in this file, we also report the more reference-sensitive $\delta$ scores.

\begin{table}[!htbp]
  \centering
  \caption{Geometry on RealVSR with HQ-derived pseudo-references. All methods use LQ inputs; Rto3D-FT uses SparkVSR-restored LQ. Best and second-best results within each reference block are \textbf{bold} and \underline{underlined}.}
  \label{tab:supp_multiref_realvsr}
  \scriptsize
  \renewcommand{\arraystretch}{0.98}
  \setlength{\tabcolsep}{4pt}
  \begin{tabular}{@{}llrrrrrrrr@{}}
    \toprule
    Reference & Method & ATE$\downarrow$ & RPE$_t\downarrow$ & RPE$_r\downarrow$
    & AbsRel$\downarrow$ & RMSE$\downarrow$ & $\delta_{1.05}\uparrow$
    & $\delta_{1.15}\uparrow$ & $\delta_{1.25}\uparrow$ \\
    \midrule
    \multirow{7}{*}{Pi3}
      & Pi3         & 0.0029 & \textbf{0.0043} & 0.2203 & \underline{0.3501} & \underline{0.9803} & \underline{0.2712} & \underline{0.4936} & \underline{0.6096} \\
      & VGGT        & \underline{0.0028} & \underline{0.0044} & \underline{0.1841} & 0.7717 & 1.2907 & 0.1689 & 0.3934 & 0.5150 \\
      & CUT3R       & \textbf{0.0027} & \textbf{0.0043} & 0.2583 & 0.7511 & 1.3651 & 0.1698 & 0.3524 & 0.4762 \\
      & MapAnything & \underline{0.0028} & \underline{0.0044} & 0.2613 & 0.5575 & 1.0979 & 0.2404 & 0.4642 & 0.5872 \\
      & GARD        & 0.0029 & 0.0045 & 0.2747 & 0.6853 & 1.2602 & 0.1966 & 0.3868 & 0.5136 \\
      & Rto3D-FT    & \underline{0.0028} & \textbf{0.0043} & 0.2222 & 0.5129 & 1.1246 & 0.1569 & 0.3925 & 0.5413 \\
      \cmidrule(lr){2-10}
      & Robust3R    & \underline{0.0028} & \textbf{0.0043} & \textbf{0.1816} & \textbf{0.3124} & \textbf{0.9130} & \textbf{0.2767} & \textbf{0.5142} & \textbf{0.6251} \\
    \midrule
    \multirow{7}{*}{VGGT}
      & Pi3         & 0.0006 & \underline{0.0008} & 0.1914 & 0.2452 & 0.2451 & 0.3667 & 0.6195 & 0.7057 \\
      & VGGT        & \textbf{0.0004} & \textbf{0.0007} & \underline{0.1530} & 0.2426 & \underline{0.2232} & \textbf{0.4402} & \textbf{0.7036} & \textbf{0.8298} \\
      & CUT3R       & \underline{0.0005} & \underline{0.0008} & 0.2348 & 0.2614 & 0.2408 & 0.3728 & 0.6128 & 0.7383 \\
      & MapAnything & 0.0006 & \underline{0.0008} & 0.2329 & 0.2617 & 0.2514 & 0.2565 & 0.5341 & 0.6844 \\
      & GARD        & 0.0006 & \underline{0.0008} & 0.2486 & 0.2856 & 0.3107 & 0.3260 & 0.6036 & 0.7084 \\
      & Rto3D-FT    & \underline{0.0005} & \underline{0.0008} & 0.1900 & \underline{0.2419} & 0.2455 & 0.2963 & 0.5851 & 0.7137 \\
      \cmidrule(lr){2-10}
      & Robust3R    & \underline{0.0005} & \textbf{0.0007} & \textbf{0.1455} & \textbf{0.2408} & \textbf{0.2230} & \underline{0.3768} & \underline{0.6604} & \underline{0.7698} \\
    \midrule
    \multirow{7}{*}{CUT3R}
      & Pi3         & 0.0076 & \underline{0.0085} & 0.2643 & 0.2835 & 1.1212 & 0.2897 & 0.5431 & 0.6469 \\
      & VGGT        & 0.0070 & \underline{0.0085} & 0.2574 & 0.2936 & 1.2027 & 0.2325 & 0.5341 & 0.6425 \\
      & CUT3R       & \textbf{0.0066} & \textbf{0.0084} & \underline{0.2318} & \underline{0.2599} & \textbf{0.9274} & \textbf{0.3000} & \textbf{0.6324} & \textbf{0.7061} \\
      & MapAnything & 0.0069 & \underline{0.0085} & 0.2845 & 0.3001 & 1.0395 & 0.2015 & 0.4791 & 0.6295 \\
      & GARD        & 0.0071 & 0.0088 & 0.3117 & 0.2906 & 1.7063 & 0.1976 & 0.5703 & 0.6456 \\
      & Rto3D-FT    & 0.0069 & \underline{0.0085} & 0.2740 & 0.2790 & 1.0809 & 0.2441 & 0.5316 & 0.6653 \\
      \cmidrule(lr){2-10}
      & Robust3R    & \underline{0.0067} & \textbf{0.0084} & \textbf{0.2312} & \textbf{0.2598} & \underline{0.9381} & \underline{0.2942} & \underline{0.6088} & \underline{0.6750} \\
    \midrule
    \multirow{7}{*}{MapAnything}
      & Pi3         & 0.1035 & 0.1441 & 0.2492 & 0.3044 & 12.6043 & 0.2476 & 0.5279 & 0.6658 \\
      & VGGT        & 0.0960 & 0.1388 & 0.2294 & 0.3927 & 14.4073 & 0.1840 & 0.4409 & 0.6014 \\
      & CUT3R       & 0.0975 & 0.1363 & 0.2701 & 0.4040 & 15.7317 & 0.1763 & 0.4127 & 0.5560 \\
      & MapAnything & 0.0966 & \underline{0.1347} & \underline{0.2139} & \textbf{0.2379} & \textbf{10.5867} & \textbf{0.4050} & \textbf{0.5978} & \textbf{0.7997} \\
      & GARD        & 0.1124 & 0.1571 & 0.2958 & 0.3348 & 13.6846 & 0.1883 & 0.4659 & 0.6278 \\
      & Rto3D-FT    & \underline{0.0941} & 0.1391 & 0.2425 & 0.3531 & 13.4721 & 0.2041 & 0.4620 & 0.6180 \\
      \cmidrule(lr){2-10}
      & Robust3R    & \textbf{0.0919} & \textbf{0.1346} & \textbf{0.2103} & \underline{0.2903} & \underline{12.0479} & \underline{0.3250} & \underline{0.5864} & \underline{0.7023} \\
    \bottomrule
  \end{tabular}
\end{table}

\begin{table}[!htbp]
  \centering
  \caption{Geometry on MVSR4$\times$ with HQ-derived pseudo-references. All methods use LQ inputs; Rto3D-FT uses SparkVSR-restored LQ. Best and second-best results within each reference block are \textbf{bold} and \underline{underlined}.}
  \label{tab:supp_multiref_mvsr}
  \scriptsize
  \renewcommand{\arraystretch}{0.98}
  \setlength{\tabcolsep}{4pt}
  \begin{tabular}{@{}llrrrrrrrr@{}}
    \toprule
    Reference & Method & ATE$\downarrow$ & RPE$_t\downarrow$ & RPE$_r\downarrow$
    & AbsRel$\downarrow$ & RMSE$\downarrow$ & $\delta_{1.05}\uparrow$
    & $\delta_{1.15}\uparrow$ & $\delta_{1.25}\uparrow$ \\
    \midrule
    \multirow{7}{*}{Pi3}
      & Pi3         & 0.0028 & \underline{0.0038} & 0.2203 & \underline{0.1955} & 0.3050 & \underline{0.3958} & 0.6538 & 0.7577 \\
      & VGGT        & 0.0034 & 0.0043 & 0.2576 & 0.2450 & 0.3344 & 0.3220 & 0.5781 & 0.6890 \\
      & CUT3R       & \underline{0.0027} & \textbf{0.0036} & 0.2474 & 0.2625 & 0.3788 & 0.2707 & 0.5533 & 0.6470 \\
      & MapAnything & 0.0029 & 0.0040 & 0.2088 & 0.1963 & \underline{0.2855} & 0.2839 & 0.6390 & \textbf{0.7686} \\
      & GARD        & 0.0030 & 0.0049 & 0.2634 & 0.2350 & 0.3293 & 0.3276 & 0.6202 & 0.7128 \\
      & Rto3D-FT    & \underline{0.0027} & \underline{0.0038} & \underline{0.1593} & 0.1985 & 0.2879 & 0.3953 & \underline{0.6583} & \underline{0.7616} \\
      \cmidrule(lr){2-10}
      & Robust3R    & \textbf{0.0026} & \textbf{0.0036} & \textbf{0.1548} & \textbf{0.1849} & \textbf{0.2729} & \textbf{0.3987} & \textbf{0.6640} & 0.7507 \\
    \midrule
    \multirow{7}{*}{VGGT}
      & Pi3         & \underline{0.0009} & 0.0012 & 0.2236 & 0.1533 & 0.1688 & \underline{0.4406} & \underline{0.7643} & \underline{0.8609} \\
      & VGGT        & 0.0014 & 0.0018 & 0.2427 & 0.2146 & 0.1977 & 0.2858 & 0.6196 & 0.7703 \\
      & CUT3R       & 0.0012 & \underline{0.0011} & 0.2349 & 0.2498 & 0.2427 & 0.2399 & 0.4952 & 0.6380 \\
      & MapAnything & 0.0010 & 0.0014 & 0.1968 & \underline{0.1519} & 0.1731 & 0.3072 & 0.6764 & 0.8153 \\
      & GARD        & 0.0012 & 0.0014 & 0.2500 & 0.2220 & 0.2110 & 0.3095 & 0.5998 & 0.7423 \\
      & Rto3D-FT    & 0.0010 & \underline{0.0011} & \underline{0.1589} & 0.1667 & \underline{0.1636} & 0.4245 & 0.7190 & 0.8363 \\
      \cmidrule(lr){2-10}
      & Robust3R    & \textbf{0.0008} & \textbf{0.0010} & \textbf{0.1546} & \textbf{0.1081} & \textbf{0.1194} & \textbf{0.4894} & \textbf{0.8408} & \textbf{0.9265} \\
    \midrule
    \multirow{7}{*}{CUT3R}
      & Pi3         & 0.0060 & 0.0075 & 0.2580 & 0.1634 & 0.9676 & 0.3679 & \underline{0.6694} & 0.7738 \\
      & VGGT        & 0.0078 & 0.0094 & 0.2880 & 0.2510 & 1.2652 & 0.2758 & 0.5350 & 0.6505 \\
      & CUT3R       & \textbf{0.0047} & \textbf{0.0060} & 0.2324 & 0.2450 & 1.4688 & 0.2553 & 0.5261 & 0.6592 \\
      & MapAnything & 0.0063 & 0.0081 & 0.2280 & 0.1930 & 1.1493 & 0.3146 & 0.6275 & 0.7423 \\
      & GARD        & 0.0064 & 0.0075 & 0.2921 & 0.2381 & 1.2119 & 0.2895 & 0.5492 & 0.6646 \\
      & Rto3D-FT    & \underline{0.0049} & \underline{0.0066} & \underline{0.2176} & \underline{0.1533} & \underline{0.9146} & \underline{0.3694} & 0.6617 & \underline{0.8073} \\
      \cmidrule(lr){2-10}
      & Robust3R    & 0.0052 & \underline{0.0066} & \textbf{0.1961} & \textbf{0.1256} & \textbf{0.7473} & \textbf{0.3991} & \textbf{0.7323} & \textbf{0.8525} \\
    \midrule
    \multirow{7}{*}{MapAnything}
      & Pi3         & 0.0603 & 0.0799 & 0.3072 & 0.1670 & 9.4308 & 0.3928 & 0.6621 & 0.7563 \\
      & VGGT        & 0.0638 & 0.0867 & 0.3340 & 0.2717 & 15.7753 & 0.2685 & 0.5320 & 0.6505 \\
      & CUT3R       & 0.0594 & \underline{0.0792} & 0.3118 & 0.2775 & 16.5711 & 0.2503 & 0.5117 & 0.6499 \\
      & MapAnything & 0.0598 & 0.0803 & 0.2729 & 0.1905 & 13.8830 & 0.3211 & 0.6441 & 0.7486 \\
      & GARD        & 0.0638 & 0.0796 & 0.3303 & 0.2679 & 15.5144 & 0.2461 & 0.5333 & 0.6453 \\
      & Rto3D-FT    & \underline{0.0585} & \textbf{0.0776} & \underline{0.2506} & \underline{0.1624} & \underline{9.3160} & \underline{0.4490} & \underline{0.6956} & \underline{0.8287} \\
      \cmidrule(lr){2-10}
      & Robust3R    & \textbf{0.0582} & \textbf{0.0776} & \textbf{0.2336} & \textbf{0.1181} & \textbf{7.2733} & \textbf{0.4815} & \textbf{0.7886} & \textbf{0.8779} \\
    \bottomrule
  \end{tabular}
\end{table}

Tables~\ref{tab:supp_multiref_realvsr} and~\ref{tab:supp_multiref_mvsr} show that Robust3R remains among the leading camera methods across pseudo-references: all observe the same motion, and Sim(3) alignment removes coordinate-gauge differences. Depth is more reference-sensitive, especially at strict $\delta$ thresholds, because scale-and-shift alignment cannot reconcile model-specific surfaces and boundaries. These results support robust pose recovery. The pseudo-depth scores, however, measure agreement with the chosen reference, not depth accuracy against measured ground truth.

\subsection{Generalization to Real Blur and Clutter}
\label{sec:supp_unseen_real_degradations}

We further evaluate camera reconstruction on two real-capture datasets outside our training distribution: ten Deblur-NeRF~\cite{ma2022deblur} scenes with captured motion blur (371 images) and five RobustNeRF~\cite{sabour2023robustnerf} scenes with physically moved distractors (666 COLMAP-registered images). We compare ScanNet-trained Pi3 (FT), released GARD (D), and our Robust3R, without dataset-specific adaptation. GARD targets motion blur, and its released code supports qualitative Deblur-NeRF inference; we thus use its pretrained weights without fine-tuning. All methods receive full-field-of-view images letterboxed to $336\times448$ in nine-view windows with stride eight and a final overlapping window (50 and 85 windows, respectively). RobustNeRF images lack temporal order, so its index-sorted windows are multi-view groups, not video clips. All quantitative results are computed under our shared protocol, not taken from GARD's paper.

We use COLMAP~\cite{schonberger2016structure} poses as references, converting Deblur-NeRF's LLFF camera axes to OpenCV. After per-window Sim(3) alignment, nATE is root-mean-square camera-center error divided by the reference centers' root-mean-square radius $r$. RPE$_t$ (norm.) is the root-mean-square, scale-corrected local-frame translation error between successive indexed views, also divided by $r$; RPE$_r$ is their mean relative-rotation geodesic error in degrees. For RobustNeRF, ``successive'' denotes image order, not elapsed time. We average windows within each scene and then scenes equally. COLMAP poses are reconstruction-derived rather than independent sensor ground truth, and neither dataset has verified dense-depth ground truth.

\begin{table}[!htbp]
  \centering
  \caption{Camera reconstruction under unseen real-world degradations. All metrics are lower-is-better. All rows are re-evaluated with the same nine-view protocol against COLMAP camera references; GARD (D) values are not taken from its paper.}
  \label{tab:supp_unseen_real_degradations}
  \small
  \setlength{\tabcolsep}{5pt}
  \begin{tabular}{@{}llccc@{}}
    \toprule
    Dataset & Method & nATE$\downarrow$ & RPE$_t$ (norm.)$\downarrow$ & RPE$_r$ ($^\circ$)$\downarrow$ \\
    \midrule
    \multirow{3}{*}{Deblur-NeRF}
      & GARD (D) & 0.0498 & 0.0812 & 0.60 \\
      & Pi3 (FT) & 0.0600 & 0.0975 & 0.65 \\
      & Robust3R & \textbf{0.0402} & \textbf{0.0676} & \textbf{0.41} \\
    \midrule
    \multirow{3}{*}{RobustNeRF}
      & GARD (D) & 0.0331 & 0.0598 & 1.42 \\
      & Pi3 (FT) & 0.0419 & 0.0727 & 1.70 \\
      & Robust3R & \textbf{0.0293} & \textbf{0.0539} & \textbf{0.72} \\
    \bottomrule
  \end{tabular}
\end{table}

Table~\ref{tab:supp_unseen_real_degradations} shows that Robust3R has the lowest error on all camera metrics for both real blur and clutter, including GARD's target blur setting. This supports transfer beyond synthetic ScanNet degradations, while the COLMAP references limit the claim to camera consistency.

\section{Fine-Grained Ablation Studies}
\label{sec:supp_fine_ablation}
Geometry ablations are evaluated on degraded ScanNet and KITTI, while restoration ablations use degraded ScanNet and RealVSR as indicated. Within each controlled comparison, variants use the same pretrained initialization, paired LQ/HQ observations, and checkpoint-selection rule. CQCD and RGDD controls follow the corresponding 6,000-update, batch-24 settings, and GGAR controls use 6,000 updates with a global batch of 144; Table~\ref{tab:supp_training_budgets} specifies the different budgets in the stage-level comparison. HQ observations are used only for training supervision; every evaluated model receives LQ inputs at test time. We report trainable-parameter counts when the architecture changes. Bold and underlined values indicate the best and second-best result per metric within each ablation; LoRA~\cite{hu2022lora} rank and block-count studies are ranked separately.

\subsection{Direct Distillation and Hierarchical Distillation}
\label{sec:supp_direct_distillation}

\begin{table}[!htbp]
  \centering
  \caption{Distillation schedules and geometry on degraded ScanNet and KITTI. Trainable parameters are in millions. Dashes mark unreported results; bold and underlined denote best and second-best per metric.}
  \label{tab:supp_training_budgets}
  \small
  \setlength{\tabcolsep}{5pt}
  \begin{tabular}{@{}lrrrrr@{}}
    \toprule
    & & \multicolumn{2}{c}{ScanNet} & \multicolumn{2}{c}{KITTI} \\
    \cmidrule(lr){3-4}\cmidrule(lr){5-6}
    Variant & Params (M) & ATE$\downarrow$ & AbsRel$\downarrow$ & ATE$\downarrow$ & AbsRel$\downarrow$ \\
    \midrule
    \multicolumn{6}{@{}l}{\emph{6,000 updates}} \\
    CQCD only & 0.59 & \underline{0.0580} & 0.0611 & \underline{0.6617} & 0.1840 \\
    RGDD only & 7.91 & 0.0724 & 0.0776 & 0.6832 & 0.1961 \\
    \midrule
    \multicolumn{6}{@{}l}{\emph{12,000 updates}} \\
    Direct & 892.37 & 0.0879 & 0.0791 & 1.3307 & 0.2446 \\
    Direct-LoRA & 0.59 & 0.0632 & 0.0765 & 0.6894 & 0.1931 \\
    CQCD only & 0.59 & \underline{0.0580} & 0.0611 & \underline{0.6617} & 0.1840 \\
    RGDD only & 7.91 & 0.0710 & 0.0754 & 0.6713 & 0.1899 \\
    CQCD+RGDD (joint) & 8.50 & 0.0598 & \underline{0.0599} & 0.6678 & \underline{0.1815} \\
    CQCD$\rightarrow$RGDD & 8.50 & \textbf{0.0573} & \textbf{0.0580} & \textbf{0.6481} & \textbf{0.1798} \\
    \bottomrule
  \end{tabular}
\end{table}

Direct distillation applies teacher-supervised pose and depth learning in one stage, without restoration-feature fusion. A frozen pretrained Pi3 teacher receives HQ clips and supplies relative-pose and depth targets, while a Pi3 student receives only the paired LQ clips. The student minimizes a weighted sum of both losses:
\begin{equation}
    \mathcal{L}_{\mathrm{direct}}
    = \alpha_p\mathcal{L}_{\mathrm{pose}}
    + \alpha_d\mathcal{L}_{\mathrm{depth}}.
\end{equation}
Direct is the variant reported in main-paper Table~\ref{tab:ablation_progressive}. It updates the Pi3 image encoder, shared decoder, camera and point decoders, and their output heads while freezing the confidence branch (892.37M trainable parameters). Direct-LoRA is an additional control for the training-budget comparison, reported only in this supplement. It uses the same direct pose and depth distillation objective as Direct but updates only the rank-8 LoRA adapters in the query, key, value, and output projections of the last 12 Pi3 encoder blocks (0.59M trainable parameters, matching CQCD only). Both controls learn from the HQ teacher's pseudo-targets rather than ground-truth labels, use pose and depth weights of 0.2 and 0.05, and omit the CQCD representation loss and restoration-feature fusion.

Table~\ref{tab:supp_training_budgets} first compares CQCD and RGDD in isolation at 6,000 updates. CQCD performs better, supporting its role in establishing coarse cross-view alignment. Direct-LoRA improves on Direct on all four metrics, but sequential CQCD$\rightarrow$RGDD outperforms both direct controls and either stage alone. CQCD-only results are unchanged at 12,000 updates because its best checkpoint was reached within the first 6,000.

The joint variant is the closest control for training order: it uses the same 12,000 updates and 8.50M adapted parameters as sequential training. The sequential variant lowers both ATE and AbsRel on ScanNet and KITTI. This comparison supports establishing relative camera geometry before using restoration features to refine dense depth.

\subsection{CQCD Ablations}
\label{sec:supp_cqcd_ablation}

\noindent\textbf{CQCD objectives and weights.} Table~\ref{tab:supp_cqcd_objectives} asks whether both representation and relative-pose distillation are needed, and how their weights in Eq.~\eqref{eq:s1_alignment} affect the result. Only these weights change; all rows use the same rank-8 LoRA and Stage~I training. The two single-objective rows perform worse than their combination, supporting complementary supervision. Our $(\lambda_h,\lambda_p)=(1,0.5)$ configuration is the fourth row; it gives the best ScanNet AbsRel and a balanced camera--depth result across datasets.

\begin{table}[!htbp]
  \centering
  \begin{minipage}[t]{0.413\linewidth}
  \vspace{0pt}
  \centering
  \caption{CQCD objective and loss-weight ablation on degraded ScanNet and KITTI.}
  \label{tab:supp_cqcd_objectives}
  \footnotesize
  \setlength{\tabcolsep}{3.0pt}
  \resizebox{\linewidth}{!}{%
  \begin{tabular}{@{}ccrrrr@{}}
    \toprule
    & & \multicolumn{2}{c}{ScanNet} & \multicolumn{2}{c}{KITTI} \\
    \cmidrule(lr){3-4}\cmidrule(lr){5-6}
    $\lambda_h$ & $\lambda_p$ & ATE$\downarrow$ & AbsRel$\downarrow$ & ATE$\downarrow$ & AbsRel$\downarrow$ \\
    \midrule
    1 & 0 & 0.0829 & 0.0688 & 0.7253 & 0.1962 \\
    0 & 1 & 0.0653 & 0.0840 & 0.6737 & 0.1903 \\
    0.5 & 0.5 & 0.0598 & 0.0652 & \textbf{0.6612} & \textbf{0.1799} \\
    1 & 0.5 & \underline{0.0580} & \textbf{0.0611} & \underline{0.6617} & \underline{0.1840} \\
    0.5 & 1 & \textbf{0.0577} & \underline{0.0623} & 0.6701 & 0.1884 \\
    \bottomrule
  \end{tabular}}
  \end{minipage}\hfill
  \begin{minipage}[t]{0.557\linewidth}
  \vspace{0pt}
  \centering
  \caption{CQCD LoRA configuration on degraded ScanNet and KITTI. Params denotes trainable parameters.}
  \label{tab:supp_lora_configuration}
  \footnotesize
  \setlength{\tabcolsep}{2.6pt}
  \resizebox{\linewidth}{!}{%
  \begin{tabular}{@{}lccrrrrr@{}}
    \toprule
    & & & & \multicolumn{2}{c}{ScanNet} & \multicolumn{2}{c}{KITTI} \\
    \cmidrule(lr){5-6}\cmidrule(lr){7-8}
    Study & Rank & Blocks & Params & ATE$\downarrow$ & AbsRel$\downarrow$ & ATE$\downarrow$ & AbsRel$\downarrow$ \\
    \midrule
    Rank & 4  & 12 & 0.29M & 0.0616 & 0.0695 & \underline{0.6721} & 0.2012 \\
    Rank & 8  & 12 & 0.59M & \underline{0.0580} & \underline{0.0611} & \textbf{0.6617} & \textbf{0.1840} \\
    Rank & 16 & 12 & 1.18M & \textbf{0.0562} & \textbf{0.0598} & 0.6752 & \underline{0.1997} \\
    \midrule
    Depth & 8 & 6  & 0.29M & 0.0633 & 0.0674 & 0.7018 & 0.2083 \\
    Depth & 8 & 12 & 0.59M & \textbf{0.0580} & \textbf{0.0611} & \textbf{0.6617} & \textbf{0.1840} \\
    Depth & 8 & 24 & 1.18M & \underline{0.0605} & \underline{0.0627} & \underline{0.6834} & \underline{0.1914} \\
    \bottomrule
  \end{tabular}}
  \end{minipage}
\end{table}

\noindent\textbf{LoRA capacity and placement.} Table~\ref{tab:supp_lora_configuration} tests whether CQCD depends on the LoRA rank or the number of adapted encoder blocks. Each study changes one factor under the same objective and training schedule. Our rank-8, last-12-block configuration is the middle row of each group. Rank 16 offers diminishing ScanNet gains but hurts KITTI transfer; six blocks appear insufficient, whereas 24 may unnecessarily alter pretrained features. The default gives the strongest KITTI results in both comparisons.

\subsection{RGDD Ablations}
\label{sec:supp_rgdd_ablation}

\noindent\textbf{HA and DA contributions.} Table~\ref{tab:supp_rgdd_components} tests whether RGDD needs restoration-feature injection both before and within geometric decoding. Only the enabled adapters change; all variants start from the same CQCD checkpoint and use the same Stage~II objectives and schedule. Our HA+DAs configuration is the last row and leads on all reported camera and depth metrics, supporting complementary input-level and decoder-level fusion.

On KITTI, adding HA to the DA-only variant reduces AbsRel from 0.1861 to 0.1798. Thus, injecting restoration features within the decoder does not make the initial fusion redundant. The two injection points let Stage~II refine the shared geometry tokens learned in Stage~I without updating the pretrained backbones.

\begin{table}[!htbp]
  \centering
  \caption{Ablation of the HA and DAs in RGDD on degraded ScanNet and KITTI.}
  \label{tab:supp_rgdd_components}
  \small
  \setlength{\tabcolsep}{5pt}
  \begin{tabular}{@{}ccrrrrr@{}}
    \toprule
    & & & \multicolumn{2}{c}{ScanNet} & \multicolumn{2}{c}{KITTI} \\
    \cmidrule(lr){4-5}\cmidrule(lr){6-7}
    HA & DAs & Params & ATE$\downarrow$ & AbsRel$\downarrow$ & ATE$\downarrow$ & AbsRel$\downarrow$ \\
    \midrule
    \checkmark & & 3.16M & 0.0598 & 0.0602 & 0.7213 & \underline{0.1846} \\
    & \checkmark & 4.76M & \underline{0.0576} & \underline{0.0584} & \underline{0.6556} & 0.1861 \\
    \checkmark & \checkmark & 7.91M & \textbf{0.0573} & \textbf{0.0580} & \textbf{0.6481} & \textbf{0.1798} \\
    \bottomrule
  \end{tabular}
\end{table}

\begin{table}[!htbp]
  \centering
  \caption{RGDD feature levels and decoder fusion locations on degraded ScanNet and KITTI.}
  \label{tab:supp_rgdd_fusion}
  \small
  \setlength{\tabcolsep}{5pt}
  \begin{tabular}{@{}lccrrrr@{}}
    \toprule
    & & & \multicolumn{2}{c}{ScanNet} & \multicolumn{2}{c}{KITTI} \\
    \cmidrule(lr){4-5}\cmidrule(lr){6-7}
    Variant & VSR blocks & DA blocks & ATE$\downarrow$ & AbsRel$\downarrow$ & ATE$\downarrow$ & AbsRel$\downarrow$ \\
    \midrule
    Single feature level & 20 & 8/20/32 & \underline{0.0576} & \underline{0.0588} & 0.6775 & 0.1977 \\
    Single decoder location & 14/20/26 & 20 & 0.0596 & 0.0608 & \textbf{0.6194} & \underline{0.1883} \\
    Multi-level fusion & 14/20/26 & 8/20/32 & \textbf{0.0573} & \textbf{0.0580} & \underline{0.6481} & \textbf{0.1798} \\
    \bottomrule
  \end{tabular}
\end{table}

\noindent\textbf{Feature and fusion locations.} Table~\ref{tab:supp_rgdd_fusion} tests whether restoration features from multiple VSR levels and injections at multiple decoder blocks are useful. Each control replaces one multi-location choice with block 20, keeping HA, CQCD initialization, and Stage~II training fixed. Our VSR 14/20/26 and DA 8/20/32 configuration is the last row. It improves both metrics over single-level features and yields better depth than single-location fusion on both datasets, although the latter has lower KITTI ATE.

With the decoder locations held fixed, using all three VSR feature levels lowers KITTI AbsRel from 0.1977 to 0.1798. This comparison attributes the depth gain to the choice of restoration features rather than to inserting more decoder adapters. It supports the role of Stage~II in recovering dense geometry after Stage~I establishes coarse camera alignment.

\begin{table}[!htbp]
  \centering
  \caption{Sensitivity of RGDD to its loss weights on degraded ScanNet and KITTI.}
  \label{tab:supp_geometry_weights}
  \small
  \setlength{\tabcolsep}{5pt}
  \begin{tabular}{@{}ccrrrr@{}}
    \toprule
    & & \multicolumn{2}{c}{ScanNet} & \multicolumn{2}{c}{KITTI} \\
    \cmidrule(lr){3-4}\cmidrule(lr){5-6}
    $\alpha_p$ & $\alpha_d$ & ATE$\downarrow$ & AbsRel$\downarrow$ & ATE$\downarrow$ & AbsRel$\downarrow$ \\
    \midrule
    0.10 & 0.05  & 0.0584 & 0.0597 & \textbf{0.6480} & 0.1799 \\
    0.20 & 0.05  & \underline{0.0573} & \underline{0.0580} & \underline{0.6481} & \underline{0.1798} \\
    0.40 & 0.05  & \textbf{0.0566} & 0.0601 & 0.6492 & 0.1803 \\
    0.20 & 0.20  & 0.0613 & \textbf{0.0555} & 0.6514 & \textbf{0.1721} \\
    \bottomrule
  \end{tabular}
\end{table}

\noindent\textbf{RGDD loss weights.} Table~\ref{tab:supp_geometry_weights} tests the sensitivity of camera and depth recovery to $(\alpha_p,\alpha_d)$ in Eq.~\eqref{eq:s2_loss}; the CQCD checkpoint, adapters, and training remain fixed. Our $(0.2,0.05)$ setting is the second row. Other weights improve individual metrics but trade camera accuracy against depth, while the default best balances both tasks across datasets.

\subsection{GGAR Ablations}
\label{sec:supp_ggar_ablation}

\noindent\textbf{Appearance-loss weight.} Table~\ref{tab:supp_rgb_weights} tests how the LPIPS term in Eq.~\eqref{eq:s3_loss} changes the pixel-fidelity/perceptual-quality trade-off; the $\ell_1$ term, FA, and Stage~III schedule stay fixed. Our $\lambda_{\mathrm{lpips}}=0.02$ setting is the second row. It substantially improves ScanNet LPIPS over pure $\ell_1$ with little PSNR loss and gives the best reported RealVSR PSNR and LPIPS.

We also tested SparkVSR's~\cite{yu2026sparkvsr} equally weighted MSE, DISTS, and adjacent-frame difference $\ell_1$ losses against paired HQ frames. After 6,000 updates, ScanNet LQ validation PSNR/LPIPS were 21.7981~dB/0.4194 without gating and 21.9943~dB/0.4073 with gating. Both settings underperformed the $\ell_1$--LPIPS configurations in Table~\ref{tab:supp_rgb_weights} on these metrics.

\begin{table}[!htbp]
  \centering
  \caption{GGAR: $\lambda_{\mathrm{lpips}}$ on degraded ScanNet and RealVSR.}
  \label{tab:supp_rgb_weights}
  \small
  \setlength{\tabcolsep}{5pt}
  \begin{tabular}{@{}crrrr@{}}
    \toprule
    & \multicolumn{2}{c}{ScanNet} & \multicolumn{2}{c}{RealVSR} \\
    \cmidrule(lr){2-3}\cmidrule(lr){4-5}
    $\lambda_{\mathrm{lpips}}$ & PSNR$\uparrow$ & LPIPS$\downarrow$ & PSNR$\uparrow$ & LPIPS$\downarrow$ \\
    \midrule
    0    & \textbf{22.4302} & 0.3999 & 19.2872 & 0.2144 \\
    0.02 & \underline{22.3980} & \underline{0.3829} & \textbf{19.4093} & \textbf{0.2132} \\
    0.05 & 22.3715 & \textbf{0.3801} & \underline{19.3899} & \underline{0.2136} \\
    \bottomrule
  \end{tabular}
\end{table}

\noindent\textbf{Geometry and confidence attribution.} Table~\ref{tab:supp_ggar_attribution} tests whether GGAR's gains come from geometric input rather than extra adapter capacity, and whether confidence gating helps. The restoration-only adapter is capacity-matched to FA; all trained variants share the Stage~III schedule. Our geometry-conditioned, confidence-gated GGAR is the last row; the SparkVSR and GGAR rows also appear in main-paper Table~\ref{tab:ablation_confidence_gate}. Although the restoration-only adapter has higher PSNR, full GGAR leads on SSIM, LPIPS, and temporal consistency, and confidence gating improves all three over the ungated variant.

\begin{table}[!htbp]
  \centering
  \caption{Stage~III restoration comparison on RealVSR under matched training settings.}
  \label{tab:supp_ggar_attribution}
  \small
  \setlength{\tabcolsep}{5pt}
  \begin{tabular}{@{}lccrrrrr@{}}
    \toprule
    Variant & Adapter input & Gate & PSNR$\uparrow$ & SSIM$\uparrow$
    & LPIPS$\downarrow$ & $\Delta$tLPIPS$\downarrow$ & NIQE$\downarrow$ \\
    \midrule
    SparkVSR & -- & -- & 19.2494 & 0.6009 & 0.2236 & 0.01407 & 7.5095 \\
    Non-geometric adapter & Restoration & No & \textbf{19.6078} & 0.6043 & 0.2200 & 0.01386 & 7.2477 \\
    GGAR w/o gating & Geometry & No & 19.2932 & \underline{0.6085} & \underline{0.2164} & \underline{0.01381} & \textbf{6.9969} \\
    Full GGAR & Geometry & Confidence & \underline{19.4093} & \textbf{0.6147} & \textbf{0.2132} & \textbf{0.01334} & \underline{7.1922} \\
    \bottomrule
  \end{tabular}
\end{table}

\section{Additional Analyses}
\label{sec:supp_additional_analysis}

\subsection{Scene-Level Reconstruction}
\label{sec:supp_scene_reconstruction}

We evaluate fused point clouds on degraded ScanNet and the KITTI odometry windows (Sec.~\ref{sec:supp_dataset_splits}). We sample the predicted point maps of 18 uniformly spaced views at a four-pixel stride, keeping finite points with positive depth and rejecting depth discontinuities at a 3\% relative threshold, without confidence filtering. We fuse the points using the predicted camera poses and align the cloud with one camera-center Sim(3) fitted over all input views, without per-frame alignment or ICP. To remove the effect of differences between the two stages' predicted poses, the \emph{ref. poses} rows instead fuse each stage's predicted point maps using the same recorded camera pose for each view. Each stage retains its own input preprocessing. Before fusion, we apply one metric scale per stage and scene or window, estimated as the median reference-to-predicted depth ratio over samples valid for both stages. We apply neither Sim(3) nor ICP in this setting. For the same views, the reference clouds fuse calibrated ScanNet sensor depths below 10 m or KITTI Velodyne returns within the left color camera's field of view, using recorded poses. We voxel-subsample both clouds at 2 cm on ScanNet and 10 cm on KITTI. Accuracy and completeness are the mean nearest-neighbor distances from prediction to reference and in the reverse direction. The F-score is the harmonic mean of the fractions of points in each direction within the distance tolerance. We use tolerances of 5 and 10 cm on ScanNet and 25 and 50 cm on KITTI, given its sparser LiDAR reference and coarser voxel grid. We weight scenes or windows equally and compare F-scores only within each dataset. D and FT denote direct inference and fine-tuning, respectively.

\begin{table}[!htbp]
  \centering
  \begin{minipage}[t]{0.478\linewidth}
  \vspace{0pt}
  \centering
  \caption{Scene-level reconstruction on 100 degraded ScanNet test scenes. Accuracy and completeness are in meters. Best and second-best scores are \textbf{bold} and \underline{underlined}, respectively, within each pose setting.}
  \label{tab:supp_scene_metrics}
  \scriptsize
  \setlength{\tabcolsep}{1.7pt}
  \begin{tabular*}{\linewidth}{@{\extracolsep{\fill}}lrrrr@{}}
    \toprule
    Method & Acc.$\downarrow$ & Comp.$\downarrow$ & F@5cm$\uparrow$ & F@10cm$\uparrow$ \\
    \midrule
    Pi3 (D) & 0.85311 & 1.28416 & 0.08764 & 0.15075 \\
    Pi3 (FT) & 0.23787 & 0.26949 & 0.22620 & 0.41136 \\
    VGGT (D) & 1.66861 & 2.31014 & 0.00975 & 0.01709 \\
    VGGT (FT) & 0.25754 & 0.27836 & 0.21296 & 0.42630 \\
    CUT3R (D) & 1.05336 & 1.71969 & 0.02149 & 0.03790 \\
    CUT3R (FT) & 0.48662 & 0.86273 & 0.07281 & 0.13212 \\
    MapAnything (D) & 1.26836 & 1.87608 & 0.03192 & 0.05436 \\
    MapAnything (FT) & 0.28909 & 0.31586 & 0.19478 & 0.32937 \\
    GARD (D) & 0.52513 & 1.08789 & 0.08067 & 0.13666 \\
    GARD (FT) & 0.52401 & 0.65959 & 0.09846 & 0.17494 \\
    Rto3D (D) & 0.26741 & 0.45168 & 0.20689 & 0.34558 \\
    Rto3D (FT) & 0.22339 & 0.25817 & 0.21485 & 0.42271 \\
    \midrule
    Robust3R (Stage I) & \underline{0.18318} & \underline{0.20555} & \underline{0.30124} & \underline{0.49907} \\
    Robust3R (Stage II) & \textbf{0.18256} & \textbf{0.18969} & \textbf{0.30675} & \textbf{0.50895} \\
    \midrule
    Robust3R (I, ref. poses) & \underline{0.07701} & \underline{0.10420} & \underline{0.64231} & \underline{0.79661} \\
    Robust3R (II, ref. poses) & \textbf{0.07649} & \textbf{0.09463} & \textbf{0.65086} & \textbf{0.81399} \\
    \bottomrule
  \end{tabular*}
  \end{minipage}\hfill
  \begin{minipage}[t]{0.494\linewidth}
  \vspace{0pt}
  \centering
  \caption{Scene-level reconstruction on eight degraded KITTI odometry windows. Accuracy and completeness are in meters. Best and second-best scores are \textbf{bold} and \underline{underlined}, respectively, within each pose setting.}
  \label{tab:supp_kitti_scene_metrics}
  \scriptsize
  \setlength{\tabcolsep}{1.7pt}
  \begin{tabular*}{\linewidth}{@{\extracolsep{\fill}}lrrrr@{}}
    \toprule
    Method & Acc.$\downarrow$ & Comp.$\downarrow$ & F@25cm$\uparrow$ & F@50cm$\uparrow$ \\
    \midrule
    Pi3 (D) & 6.12117 & 4.09917 & 0.03559 & 0.08653 \\
    Pi3 (FT) & 3.99908 & 5.09337 & 0.05371 & 0.10719 \\
    VGGT (D) & 4.95365 & 13.11763 & 0.03168 & 0.06073 \\
    VGGT (FT) & 3.87459 & 4.98453 & 0.05067 & 0.11588 \\
    CUT3R (D) & 320.28688 & 268.08617 & 0.00023 & 0.00054 \\
    CUT3R (FT) & 4.81141 & 8.50696 & 0.03085 & 0.06927 \\
    MapAnything (D) & 85.86873 & 90.65689 & 0.02168 & 0.03346 \\
    MapAnything (FT) & 4.07618 & 6.74563 & 0.02688 & 0.05620 \\
    GARD (D) & 34.36191 & 32.27240 & 0.00654 & 0.01521 \\
    GARD (FT) & 226.98847 & 172.71173 & 0.00410 & 0.00684 \\
    Rto3D (D) & 7.33927 & 4.37508 & 0.02958 & 0.06561 \\
    Rto3D (FT) & 4.45610 & 4.55867 & 0.04978 & 0.11716 \\
    \midrule
    Robust3R (Stage I) & \underline{3.54201} & \underline{3.60347} & \underline{0.05574} & \underline{0.12480} \\
    Robust3R (Stage II) & \textbf{2.77076} & \textbf{3.58797} & \textbf{0.06144} & \textbf{0.13943} \\
    \midrule
    Robust3R (I, ref. poses) & \underline{2.18126} & \underline{3.00295} & \underline{0.10397} & \underline{0.25499} \\
    Robust3R (II, ref. poses) & \textbf{2.16525} & \textbf{2.92355} & \textbf{0.13165} & \textbf{0.28720} \\
    \bottomrule
  \end{tabular*}
  \end{minipage}
\end{table}

Tables~\ref{tab:supp_scene_metrics} and~\ref{tab:supp_kitti_scene_metrics} show that both Robust3R stages outperform the direct and fine-tuned baselines on all four metrics when fusing with predicted poses. Stage~I establishes coarse cross-view alignment, and Stage~II improves every fusion metric further. The \emph{ref. poses} rows distinguish improved point maps from improved poses: once both stages use identical poses for fusion, the Stage~II gains cannot come from a better predicted trajectory.

With reference poses, Stage~II reduces ScanNet completeness error from 0.10420 to 0.09463~m and raises F@10cm from 0.79661 to 0.81399. The completeness gain means that reference surfaces are better covered, rather than predictions merely lying closer to the reference. On KITTI, F@25cm and F@50cm both improve, so the gain is not confined to one tolerance. These results support fine-grained geometry refinement after coarse camera alignment. The control fixes fusion poses but does not isolate depth from other pipeline differences.

\subsection{Fixed-Geometry Appearance Reprojection}
\label{sec:supp_fixed_geometry_reprojection}

We evaluate cross-view color consistency on ScanNet using the same sensor depth and recorded poses for all variants. We register depth to the RGB grid using camera calibration and z-buffering, then warp RGB in both directions at frame offsets of one and four. We keep only in-bounds samples with valid depth whose projected depth $z$ agrees with all four target depths used for bilinear interpolation within $0.03\,\mathrm{m}+0.01z$. On RGB scaled to $[0,1]$, Warp-L1 averages the absolute RGB differences at corresponding pixels, and Residual-L1 averages the absolute difference between the signed RGB warp residuals of the restored and HQ frames. The latter checks whether the restored output matches HQ cross-view color changes rather than simply making them smaller. We average over valid pixels within each scene and weight scenes equally. In Table~\ref{tab:supp_fixed_geometry_reprojection}, SparkVSR (row 1), the non-geometric adapter (row 2), and full GGAR (row 5) correspond to their counterparts in Table~\ref{tab:supp_ggar_attribution}. The non-geometric adapter plays the same restoration-only control role. Rows 3 and 4 use the same checkpoint as row 5, without retraining. Row 4 sets the confidence gate to 1 at inference and is thus distinct from the separately trained \emph{GGAR w/o gating} in Table~\ref{tab:supp_ggar_attribution}. Row 3 has no counterpart in that table: we cyclically shift only the geometry features along the time axis by $\lfloor n/2\rfloor$ frames within each clip of $n$ valid frames, keeping the input frame order, restoration latent, and confidence gate fixed. This pairs a frame with geometry features from a different time step and tests the importance of frame-aligned geometry.

\begin{table}[!htbp]
  \centering
  \caption{Fixed-geometry RGB reprojection on LQ ScanNet.}
  \label{tab:supp_fixed_geometry_reprojection}
  \small
  \begin{tabular}{@{}lrr@{}}
    \toprule
    Method & Warp-L1$\downarrow$ & Residual-L1$\downarrow$ \\
    \midrule
    SparkVSR & 0.02476 & 0.02990 \\
    Non-geometric adapter & 0.02507 & 0.03079 \\
    \midrule
    GGAR (temporally shifted geometry) & 0.02569 & 0.03080 \\
    GGAR (gate set to 1 at inference) & 0.03155 & 0.03586 \\
    Full GGAR & 0.02456 & 0.02971 \\
    \bottomrule
  \end{tabular}
\end{table}

Full GGAR in Table~\ref{tab:supp_fixed_geometry_reprojection} achieves the lowest mean Warp-L1 (0.02456) and Residual-L1 (0.02971), ahead of SparkVSR and the non-geometric adapter on both metrics. Both errors rise when the gate is set to 1 (row 4: 0.03155 and 0.03586) or when the geometry features are shifted (row 3: 0.02569 and 0.03080). Because these two comparisons use the same trained model, they support the main paper's claim that retaining confidence gating and using frame-aligned geometry help GGAR restore colors that are consistent across views.

\subsection{Efficiency and Model Size}
\label{sec:supp_efficiency}

\begin{table}[!htbp]
  \centering
  \caption{Model size and inference cost by output type. Total parameters include the networks and adapters loaded for each path, excluding the text encoder whose prompt embedding is cached. Adapted parameters count weights updated during training and are cumulative across the stages used by each Robust3R path. Memory is peak allocated GPU memory in decimal GB.}
  \label{tab:supp_efficiency}
  \small
  \setlength{\tabcolsep}{5pt}
  \begin{tabular}{@{}lrrrr@{}}
    \toprule
    Method & Total params (M) & Adapted params (M) & Time (s) & Memory (GB) \\
    \midrule
    \multicolumn{5}{@{}l}{\textit{Reconstruction (geometry only)}} \\
    Pi3 & 958.70 & 0 & 0.248 & 6.08 \\
    Robust3R (Stage~I) & 959.29 & 0.59 & 0.250 & 5.98 \\
    Robust3R (Stage~II) & 6,760.20 & 8.50 & 0.915 & 18.24 \\
    \midrule
    \multicolumn{5}{@{}l}{\textit{Restoration (RGB only)}} \\
    SparkVSR & 5,787.18 & 0 & 1.067 & 16.40 \\
    Robust3R (Stage~III) & 6,760.73 & 9.04 & 1.507 & 20.34 \\
    \midrule
    \multicolumn{5}{@{}l}{\textit{Joint reconstruction and restoration (geometry + RGB)}} \\
    Rto3D-FT & 6,745.88 & 958.70 & 1.324 & 22.15 \\
    Robust3R (full) & 6,760.73 & 9.04 & 1.540 & 20.36 \\
    \bottomrule
  \end{tabular}
\end{table}

Table~\ref{tab:supp_efficiency} groups methods by output. The geometry-only paths skip RGB decoding, while the Stage~III restoration path still computes geometry features and confidence for GGAR. For both outputs, Rto3D-FT reconstructs from SparkVSR-restored frames, whereas Robust3R shares one backbone forward pass.

Each path runs in a fresh process on one NVIDIA H20 with BF16 autocast and the same synthetic 9-frame $448\times336$ GPU input. We synchronize CUDA around each forward and report mean latency and peak allocated memory over five runs after two warm-ups, excluding model loading, prompt encoding, and I/O. SparkVSR uses one denoiser forward at timestep 399 with input noise step zero.

Stage~I has nearly the same latency as Pi3, while Stages~II and~III spend more time exchanging features between the reconstruction and restoration backbones. Compared with Rto3D-FT, full Robust3R adapts fewer parameters (9.04M vs.\ 958.70M) and uses less peak memory (20.36 vs.\ 22.15~GB). Its latency is higher: 1.540~s, compared with 1.324~s for Rto3D-FT.

\subsection{Failure Case Under Severe Degradation}
\label{sec:supp_failure_case}

\begin{figure}[!htbp]
  \centering
  \includegraphics[width=\textwidth]{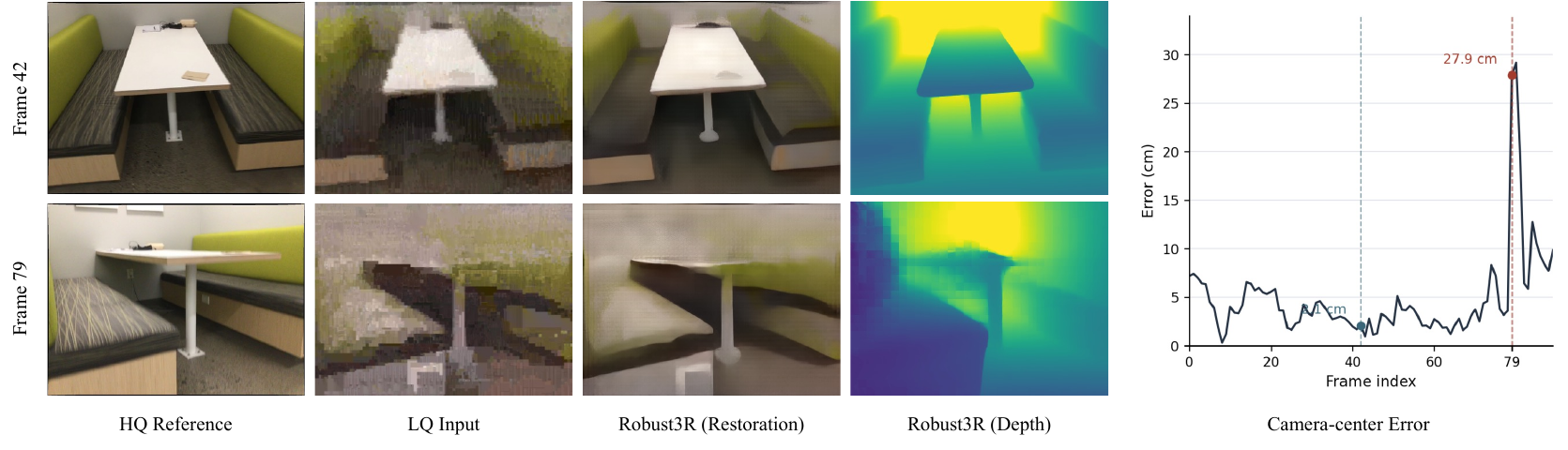}
  \caption{Localized failure under severe degradation in ScanNet.}
  \label{fig:supp_failure_case}
\end{figure}

Although Robust3R performs well on 3D reconstruction and RGB restoration from degraded videos, severe corruption can still obscure the geometric cues and fine details needed for both tasks. Figure~\ref{fig:supp_failure_case} illustrates this limitation on a degraded ScanNet sequence (\texttt{scene0801\_00}). The overall reconstruction achieves an F-score of 0.782 at 10\,cm, with a median camera-center error of 3.6\,cm, but both geometry and appearance degrade locally. Compared with the less degraded frame 42 (top), frame 79 (bottom) shows a higher depth AbsRel against the sensor measurements, 0.251 versus 0.062, using one common sequence-level scale. At frame 79, the camera-center error also jumps from 3.6\,cm in the preceding frame to 27.9\,cm, while Stage~III recovers little of the missing detail. At the restoration output resolution, PSNR rises from 15.8 to 16.7\,dB, a gain of only 0.9\,dB.

\section{Extended Quantitative Results}
\label{sec:supp_qualitative}
Tables~\ref{tab:supp_full_lq_camera} and~\ref{tab:supp_full_lq_depth} extend main-paper Tables~\ref{tab:synthetic_camera} and~\ref{tab:synthetic_depth} (LQ), while Tables~\ref{tab:supp_full_hq_camera} and~\ref{tab:supp_full_hq_depth} split its Table~\ref{tab:hq_geometry} (HQ) into camera and depth results. These tables also report Stage~I results, RMSE, and tighter depth thresholds (Sec.~\ref{sec:supp_multi_reference}), as well as camera and depth results on HQ TUM-dynamics sequences.

On HQ ScanNet, both stages match frozen Pi3 at $\delta_{1.25}=0.9930$. Stage~II also reduces ATE from 0.0316 to 0.0308 on these clean inputs. Together with the LQ gains, this supports the main paper's claim that the same adapted model can improve reconstruction on degraded inputs while retaining its performance on clean inputs.

\begin{table}[!htbp]
  \centering
  \caption{Camera estimation on LQ inputs. Best and second-best scores are \textbf{bold} and \underline{underlined}, respectively.}
  \label{tab:supp_full_lq_camera}
  \scriptsize
  \renewcommand{\arraystretch}{0.95}
  \setlength{\tabcolsep}{2pt}
  \resizebox{0.80\linewidth}{!}{%
  \begin{tabular}{@{}lrrrrrrrrrrrr@{}}
    \toprule
     & \multicolumn{3}{c}{ScanNet (Seen)} & \multicolumn{3}{c}{KITTI} & \multicolumn{3}{c}{Sintel} & \multicolumn{3}{c}{TUM-dynamics} \\
    \cmidrule(lr){2-4}\cmidrule(lr){5-7}\cmidrule(lr){8-10}\cmidrule(lr){11-13}
    Method & ATE$\downarrow$ & RPE$_t\downarrow$ & RPE$_r\downarrow$ & ATE$\downarrow$ & RPE$_t\downarrow$ & RPE$_r\downarrow$ & ATE$\downarrow$ & RPE$_t\downarrow$ & RPE$_r\downarrow$ & ATE$\downarrow$ & RPE$_t\downarrow$ & RPE$_r\downarrow$ \\
    \midrule
    Pi3 (D) & 0.1911 & 0.0685 & 2.8992 & 1.7167 & 1.2471 & 0.4282 & 0.3753 & 0.1398 & 3.6540 & 0.0880 & 0.0537 & 1.4738 \\
    Pi3 (FT) & 0.1066 & 0.0407 & 1.7769 & 1.0781 & 0.8910 & 0.4078 & 0.3084 & 0.1342 & 1.8366 & 0.0485 & 0.0391 & 0.8398 \\
    VGGT (D) & 0.3014 & 0.1065 & 3.2764 & 6.1502 & 2.8869 & 2.3517 & 0.5318 & 0.2702 & 3.6812 & 0.1092 & 0.0702 & 3.0646 \\
    VGGT (FT) & 0.1354 & 0.0565 & 2.0060 & 1.8579 & 0.9133 & 1.2411 & 0.3541 & 0.1796 & 3.3903 & 0.0530 & 0.0465 & 1.3737 \\
    CUT3R (D) & 0.3079 & 0.0633 & 2.2263 & 6.8025 & 3.5799 & 1.1304 & 0.4031 & 0.1599 & 1.5856 & 0.1473 & 0.0496 & 1.6767 \\
    CUT3R (FT) & 0.1581 & 0.0432 & 1.8527 & 2.5535 & 1.1937 & 1.0276 & 0.3041 & 0.1492 & 1.8507 & 0.0818 & 0.0376 & 0.9070 \\
    MapAnything (D) & 0.2822 & 0.1205 & 3.2882 & 7.1596 & 4.3243 & 0.7826 & 0.4450 & 0.1400 & 2.1657 & 0.1141 & 0.0753 & 0.9721 \\
    MapAnything (FT) & 0.1269 & 0.0591 & 2.6746 & 2.3200 & 1.4184 & 0.9449 & 0.3609 & 0.1430 & 3.0148 & 0.0734 & 0.0497 & 1.1721 \\
    GARD (D) & 0.1878 & 0.0780 & 3.1201 & 4.3985 & 2.5962 & 0.7116 & 0.4274 & 0.1919 & 1.3125 & 0.1351 & 0.0622 & 1.6826 \\
    GARD (FT) & 0.1341 & 0.0607 & 2.1017 & 5.3846 & 3.6077 & 0.8064 & 0.3479 & 0.1749 & 1.3358 & 0.1077 & 0.0548 & 1.1571 \\
    Rto3D (D) & 0.0981 & 0.0403 & 1.3685 & 0.9299 & 0.9134 & 0.3466 & 0.3168 & 0.1104 & 1.9397 & 0.0547 & 0.0354 & 0.9220 \\
    Rto3D (FT) & 0.0693 & 0.0271 & 0.9971 & 0.7024 & 0.6895 & 0.3601 & 0.3399 & 0.1260 & 1.8747 & 0.0539 & 0.0226 & 0.6863 \\
    \midrule
    Robust3R (SI) & \underline{0.0580} & \underline{0.0260} & \underline{0.8318} & \underline{0.6617} & \underline{0.5611} & \textbf{0.3151} & \textbf{0.2710} & \underline{0.1052} & \underline{1.3048} & \underline{0.0329} & \underline{0.0209} & \underline{0.6304} \\
    Robust3R (SII) & \textbf{0.0573} & \textbf{0.0244} & \textbf{0.8205} & \textbf{0.6481} & \textbf{0.5400} & \underline{0.3187} & \underline{0.2770} & \textbf{0.1005} & \textbf{1.2993} & \textbf{0.0298} & \textbf{0.0191} & \textbf{0.5954} \\
    \bottomrule
  \end{tabular}}
\end{table}

\begin{table}[!htbp]
  \centering
  \caption{Camera estimation on HQ inputs. Best and second-best scores are \textbf{bold} and \underline{underlined}, respectively.}
  \label{tab:supp_full_hq_camera}
  \scriptsize
  \renewcommand{\arraystretch}{0.95}
  \setlength{\tabcolsep}{2pt}
  \resizebox{0.80\linewidth}{!}{%
  \begin{tabular}{@{}lrrrrrrrrrrrr@{}}
    \toprule
     & \multicolumn{3}{c}{ScanNet (Seen)} & \multicolumn{3}{c}{KITTI} & \multicolumn{3}{c}{Sintel} & \multicolumn{3}{c}{TUM-dynamics} \\
    \cmidrule(lr){2-4}\cmidrule(lr){5-7}\cmidrule(lr){8-10}\cmidrule(lr){11-13}
    Method & ATE$\downarrow$ & RPE$_t\downarrow$ & RPE$_r\downarrow$ & ATE$\downarrow$ & RPE$_t\downarrow$ & RPE$_r\downarrow$ & ATE$\downarrow$ & RPE$_t\downarrow$ & RPE$_r\downarrow$ & ATE$\downarrow$ & RPE$_t\downarrow$ & RPE$_r\downarrow$ \\
    \midrule
    Pi3 (D) & 0.0316 & 0.0135 & \underline{0.3636} & 0.5060 & 0.2992 & \underline{0.1102} & \textbf{0.0938} & 0.0523 & 0.2952 & 0.0141 & \underline{0.0092} & 0.3119 \\
    Pi3 (FT) & 0.0372 & 0.0136 & 0.3993 & 0.4569 & 0.2665 & 0.1934 & 0.1292 & 0.0624 & 0.4471 & 0.0178 & 0.0094 & 0.3176 \\
    VGGT (D) & 0.0398 & 0.0170 & 0.4075 & 0.4172 & \underline{0.2306} & 0.1954 & 0.1785 & 0.0812 & 0.6464 & \textbf{0.0134} & 0.0107 & 0.3186 \\
    VGGT (FT) & 0.0419 & 0.0164 & 0.4255 & \underline{0.4031} & 0.2844 & 0.2158 & 0.1558 & 0.0527 & 0.7306 & 0.0163 & 0.0104 & 0.3322 \\
    CUT3R (D) & 0.0949 & 0.0239 & 0.6178 & 1.1770 & 0.5711 & 0.3152 & 0.3159 & 0.0844 & 1.0605 & 0.0471 & 0.0159 & 0.4877 \\
    CUT3R (FT) & 0.1352 & 0.0205 & 0.6801 & 2.0783 & 0.5992 & 0.3557 & 0.2384 & 0.0693 & 1.5959 & 0.0601 & 0.0130 & 0.4393 \\
    MapAnything (D) & 0.0702 & 0.0300 & 0.8980 & 1.5784 & 0.8947 & 0.3086 & 0.1941 & 0.0897 & 0.8113 & 0.0313 & 0.0222 & 0.4237 \\
    MapAnything (FT) & 0.0573 & 0.0229 & 0.6830 & 0.9851 & 0.6418 & 0.4070 & 0.1946 & 0.0812 & 0.9621 & 0.0280 & 0.0162 & 0.3865 \\
    GARD (D) & 0.0410 & 0.0209 & 0.5875 & 0.4162 & 0.2903 & 0.3877 & 0.1750 & 0.0877 & 0.7161 & 0.0147 & 0.0162 & 0.3813 \\
    GARD (FT) & 0.0419 & 0.0244 & 0.8099 & 0.5823 & 0.5034 & 0.4381 & 0.2543 & 0.1131 & 0.8155 & 0.0186 & 0.0155 & 0.4023 \\
    Rto3D (D) & 0.0350 & 0.0158 & 0.4014 & 0.4847 & 0.2970 & 0.1966 & 0.1430 & 0.0698 & 0.5033 & 0.0149 & 0.0107 & 0.3373 \\
    Rto3D (FT) & 0.0361 & 0.0141 & 0.4074 & 0.5171 & 0.3214 & 0.2277 & 0.1323 & 0.0523 & 0.5575 & 0.0183 & 0.0101 & 0.3373 \\
    \midrule
    Robust3R (SI) & \underline{0.0313} & \underline{0.0134} & \textbf{0.3627} & 0.4379 & 0.2602 & \textbf{0.1088} & \underline{0.0962} & \underline{0.0466} & \textbf{0.2930} & \underline{0.0140} & \textbf{0.0090} & \underline{0.3115} \\
    Robust3R (SII) & \textbf{0.0308} & \textbf{0.0131} & 0.3644 & \textbf{0.3471} & \textbf{0.1809} & 0.1155 & 0.1154 & \textbf{0.0421} & \underline{0.2938} & 0.0150 & \underline{0.0092} & \textbf{0.3104} \\
    \bottomrule
  \end{tabular}}
\end{table}

\begin{table}[!htbp]
  \centering
  \caption{Video-depth estimation on LQ inputs. Best and second-best scores are \textbf{bold} and \underline{underlined}, respectively.}
  \label{tab:supp_full_lq_depth}
  \scriptsize
  \renewcommand{\arraystretch}{0.95}
  \setlength{\tabcolsep}{1.6pt}
  \resizebox{\linewidth}{!}{%
  \begin{tabular}{@{}lrrrrrrrrrrrrrrrrrrrr@{}}
    \toprule
     & \multicolumn{5}{c}{ScanNet (Seen)} & \multicolumn{5}{c}{KITTI} & \multicolumn{5}{c}{Sintel} & \multicolumn{5}{c}{TUM-dynamics} \\
    \cmidrule(lr){2-6}\cmidrule(lr){7-11}\cmidrule(lr){12-16}\cmidrule(lr){17-21}
    Method & AbsRel$\downarrow$ & RMSE$\downarrow$ & $\delta_{1.05}\uparrow$ & $\delta_{1.15}\uparrow$ & $\delta_{1.25}\uparrow$ & AbsRel$\downarrow$ & RMSE$\downarrow$ & $\delta_{1.05}\uparrow$ & $\delta_{1.15}\uparrow$ & $\delta_{1.25}\uparrow$ & AbsRel$\downarrow$ & RMSE$\downarrow$ & $\delta_{1.05}\uparrow$ & $\delta_{1.15}\uparrow$ & $\delta_{1.25}\uparrow$ & AbsRel$\downarrow$ & RMSE$\downarrow$ & $\delta_{1.05}\uparrow$ & $\delta_{1.15}\uparrow$ & $\delta_{1.25}\uparrow$ \\
    \midrule
    Pi3 (D) & 0.1836 & 0.5009 & 0.2972 & 0.5798 & 0.7154 & 0.2046 & 7.5626 & 0.1961 & 0.5033 & 0.6732 & 0.4607 & 5.7711 & 0.1704 & 0.3927 & 0.5168 & 0.2755 & 1.7322 & 0.2071 & 0.4369 & 0.5897 \\
    Pi3 (FT) & 0.1064 & 0.2996 & 0.6156 & 0.8091 & 0.8924 & 0.2369 & 8.7980 & 0.1324 & 0.3654 & 0.5595 & 0.4806 & 5.6398 & 0.1592 & 0.3714 & 0.4991 & 0.1821 & 1.4166 & 0.4530 & 0.6939 & 0.7586 \\
    VGGT (D) & 0.2871 & 0.6785 & 0.1287 & 0.3494 & 0.5183 & 0.4034 & 11.9650 & 0.0747 & 0.2124 & 0.3346 & 0.6255 & 5.9406 & 0.1235 & 0.3108 & 0.4404 & 0.3236 & 1.7999 & 0.1256 & 0.3444 & 0.5036 \\
    VGGT (FT) & 0.1024 & 0.2988 & 0.6014 & 0.7917 & 0.8889 & 0.2076 & 8.6710 & 0.1752 & 0.4660 & 0.6511 & 0.4424 & 5.6224 & 0.1718 & 0.4143 & 0.4877 & 0.1711 & 1.4095 & 0.4339 & 0.6893 & 0.7664 \\
    CUT3R (D) & 0.3857 & 0.9050 & 0.0991 & 0.2733 & 0.4115 & 0.4251 & 12.4416 & 0.0652 & 0.1882 & 0.2989 & 0.6373 & 5.9587 & 0.1220 & 0.3084 & 0.4407 & 0.4220 & 2.1074 & 0.1398 & 0.3469 & 0.4929 \\
    CUT3R (FT) & 0.1760 & 0.3973 & 0.4106 & 0.7549 & 0.8673 & 0.3749 & 11.2816 & 0.0822 & 0.2319 & 0.3636 & 0.5523 & 5.8185 & 0.1301 & 0.3274 & 0.4631 & 0.2324 & 1.5321 & 0.3419 & 0.6266 & 0.7238 \\
    MapAnything (D) & 0.2334 & 0.5881 & 0.1630 & 0.4284 & 0.6107 & 0.4214 & 12.4353 & 0.0645 & 0.1849 & 0.2951 & 0.5863 & 5.9358 & 0.1274 & 0.3148 & 0.4365 & 0.2784 & 1.7077 & 0.1665 & 0.4223 & 0.5754 \\
    MapAnything (FT) & 0.1354 & 0.3277 & 0.5208 & 0.7921 & 0.8790 & 0.2896 & 9.9676 & 0.1041 & 0.3006 & 0.4705 & 0.4964 & 5.6554 & 0.1502 & 0.3571 & 0.4709 & 0.2051 & 1.4284 & 0.3912 & 0.6612 & 0.7611 \\
    GARD (D) & 0.2148 & 0.5449 & 0.2361 & 0.5112 & 0.6683 & 0.3801 & 11.5672 & 0.0782 & 0.2235 & 0.3499 & 0.6257 & 5.9515 & 0.1384 & 0.3285 & 0.4496 & 0.3000 & 1.8268 & 0.1720 & 0.3677 & 0.5449 \\
    GARD (FT) & 0.1965 & 0.5200 & 0.2599 & 0.5570 & 0.7102 & 0.3377 & 11.3735 & 0.0834 & 0.2379 & 0.3829 & 0.6261 & 5.9634 & 0.1377 & 0.3214 & 0.4463 & 0.2556 & 1.7106 & 0.2107 & 0.4678 & 0.6238 \\
    Rto3D (D) & 0.1212 & 0.4181 & 0.5244 & 0.7520 & 0.8464 & 0.2035 & 7.4661 & 0.2008 & 0.5074 & 0.6818 & 0.4224 & 5.5840 & 0.1858 & 0.4300 & 0.5294 & 0.1725 & 1.3601 & 0.4953 & 0.6790 & 0.7308 \\
    Rto3D (FT) & 0.0698 & 0.2984 & 0.6311 & 0.8540 & 0.9370 & 0.1997 & 7.3867 & 0.1941 & 0.5076 & 0.7097 & 0.4079 & 5.3531 & 0.1843 & 0.4211 & 0.5238 & 0.1617 & 1.2199 & 0.5090 & 0.7128 & 0.7963 \\
    \midrule
    Robust3R (SI) & \underline{0.0611} & \underline{0.2305} & \underline{0.6974} & \underline{0.8908} & \underline{0.9375} & \underline{0.1840} & \underline{7.0881} & \underline{0.2076} & \underline{0.5359} & \underline{0.7098} & \underline{0.3989} & \textbf{5.2107} & \underline{0.1962} & \textbf{0.4474} & \textbf{0.5709} & \underline{0.1314} & \underline{1.0659} & \underline{0.5149} & \underline{0.7349} & \underline{0.8025} \\
    Robust3R (SII) & \textbf{0.0580} & \textbf{0.2207} & \textbf{0.7156} & \textbf{0.8999} & \textbf{0.9428} & \textbf{0.1798} & \underline{6.9619} & \textbf{0.2219} & \textbf{0.5589} & \textbf{0.7226} & \textbf{0.3822} & \underline{5.2435} & \textbf{0.2018} & \underline{0.4416} & \underline{0.5668} & \textbf{0.1206} & \textbf{0.9782} & \textbf{0.5511} & \textbf{0.7515} & \textbf{0.8427} \\
    \bottomrule
  \end{tabular}}
\end{table}

\begin{table}[!htbp]
  \centering
  \caption{Video-depth estimation on HQ inputs. Best and second-best scores are \textbf{bold} and \underline{underlined}, respectively.}
  \label{tab:supp_full_hq_depth}
  \scriptsize
  \renewcommand{\arraystretch}{0.95}
  \setlength{\tabcolsep}{1.6pt}
  \resizebox{\linewidth}{!}{%
  \begin{tabular}{@{}lrrrrrrrrrrrrrrrrrrrr@{}}
    \toprule
     & \multicolumn{5}{c}{ScanNet (Seen)} & \multicolumn{5}{c}{KITTI} & \multicolumn{5}{c}{Sintel} & \multicolumn{5}{c}{TUM-dynamics} \\
    \cmidrule(lr){2-6}\cmidrule(lr){7-11}\cmidrule(lr){12-16}\cmidrule(lr){17-21}
    Method & AbsRel$\downarrow$ & RMSE$\downarrow$ & $\delta_{1.05}\uparrow$ & $\delta_{1.15}\uparrow$ & $\delta_{1.25}\uparrow$ & AbsRel$\downarrow$ & RMSE$\downarrow$ & $\delta_{1.05}\uparrow$ & $\delta_{1.15}\uparrow$ & $\delta_{1.25}\uparrow$ & AbsRel$\downarrow$ & RMSE$\downarrow$ & $\delta_{1.05}\uparrow$ & $\delta_{1.15}\uparrow$ & $\delta_{1.25}\uparrow$ & AbsRel$\downarrow$ & RMSE$\downarrow$ & $\delta_{1.05}\uparrow$ & $\delta_{1.15}\uparrow$ & $\delta_{1.25}\uparrow$ \\
    \midrule
    Pi3 (D) & \textbf{0.0181} & 0.0954 & \textbf{0.9543} & 0.9886 & \underline{0.9930} & \textbf{0.0645} & \textbf{3.0474} & \textbf{0.5400} & \textbf{0.9040} & \textbf{0.9676} & 0.2328 & \underline{3.1021} & \textbf{0.3655} & \textbf{0.6012} & \textbf{0.7092} & \textbf{0.0476} & \textbf{0.4779} & \underline{0.8084} & 0.9436 & \textbf{0.9674} \\
    Pi3 (FT) & 0.0231 & 0.0982 & 0.9149 & 0.9858 & \textbf{0.9932} & 0.1039 & 4.9554 & 0.3495 & 0.7407 & 0.8877 & 0.2287 & 4.0932 & 0.2960 & 0.5354 & 0.6466 & 0.0735 & 0.6693 & 0.6858 & 0.8709 & 0.9362 \\
    VGGT (D) & 0.0257 & 0.1371 & 0.8998 & 0.9789 & 0.9874 & 0.1041 & 4.8769 & 0.3301 & 0.7613 & 0.9051 & 0.2752 & 5.1769 & 0.2931 & 0.5581 & 0.6595 & 0.0744 & 0.6531 & 0.7168 & 0.9049 & 0.9325 \\
    VGGT (FT) & 0.0226 & 0.0982 & 0.9174 & 0.9855 & \underline{0.9930} & 0.1113 & 6.0611 & 0.3421 & 0.7352 & 0.8680 & 0.2617 & 4.6507 & 0.2618 & 0.5064 & 0.6405 & 0.0697 & 0.7674 & 0.7102 & 0.8652 & 0.9244 \\
    CUT3R (D) & 0.0579 & 0.1890 & 0.6060 & 0.9139 & 0.9660 & 0.1486 & 6.0345 & 0.2323 & 0.5935 & 0.7931 & 0.6096 & 6.3370 & 0.1519 & 0.3793 & 0.5110 & 0.1029 & 1.0081 & 0.5394 & 0.8277 & 0.8863 \\
    CUT3R (FT) & 0.0659 & 0.1919 & 0.5805 & 0.8911 & 0.9592 & 0.2042 & 6.2947 & 0.1563 & 0.4142 & 0.6156 & 0.4873 & 5.2221 & 0.1466 & 0.3633 & 0.5028 & 0.1363 & 1.1782 & 0.4235 & 0.7238 & 0.8218 \\
    MapAnything (D) & 0.0445 & 0.2797 & 0.7388 & 0.9606 & 0.9831 & 0.5041 & 13.0775 & 0.0607 & 0.1719 & 0.2708 & 0.3476 & 4.5427 & 0.2560 & 0.5436 & 0.6703 & 0.1016 & 0.9860 & 0.6657 & 0.9109 & 0.9398 \\
    MapAnything (FT) & 0.0418 & 0.1360 & 0.7579 & 0.9546 & 0.9821 & 0.1687 & 7.0309 & 0.1841 & 0.5176 & 0.7477 & 0.3112 & 4.6137 & 0.2507 & 0.5435 & 0.6676 & 0.0838 & 0.8430 & 0.6402 & 0.8711 & 0.9328 \\
    GARD (D) & 0.0626 & 0.1904 & 0.8793 & 0.9447 & 0.9478 & 0.1195 & 4.4878 & 0.3742 & 0.7718 & 0.8572 & 0.2895 & 4.6602 & 0.2934 & 0.5023 & 0.6050 & 0.0881 & 0.9325 & 0.7903 & 0.9299 & 0.9541 \\
    GARD (FT) & 0.0612 & 0.1893 & 0.8081 & 0.9409 & 0.9551 & 0.2341 & 5.3580 & 0.2854 & 0.6580 & 0.8124 & 0.3618 & 4.8840 & 0.2610 & 0.4823 & 0.5671 & 0.0895 & 0.7739 & 0.6639 & 0.8894 & 0.9393 \\
    Rto3D (D) & 0.0218 & 0.1110 & 0.9303 & 0.9832 & 0.9907 & 0.0977 & 4.5011 & 0.3894 & 0.7897 & 0.9126 & 0.2755 & 3.7226 & 0.2549 & 0.5323 & 0.6664 & 0.0600 & 0.6361 & 0.7719 & 0.9102 & 0.9434 \\
    Rto3D (FT) & 0.0229 & 0.1022 & 0.9169 & 0.9848 & 0.9923 & 0.1059 & 4.5712 & 0.3401 & 0.7564 & 0.8807 & 0.2539 & 4.1486 & 0.2395 & 0.5534 & 0.6811 & 0.0749 & 0.6560 & 0.6639 & 0.8670 & 0.9219 \\
    \midrule
    Robust3R (SI) & \underline{0.0183} & \textbf{0.0939} & \underline{0.9526} & \underline{0.9887} & \underline{0.9930} & 0.0696 & 3.1738 & 0.5169 & 0.8782 & 0.9583 & \underline{0.2141} & \textbf{3.0884} & \underline{0.3475} & \underline{0.5957} & \underline{0.6980} & \underline{0.0486} & \underline{0.4922} & \textbf{0.8129} & \textbf{0.9449} & \underline{0.9606} \\
    Robust3R (SII) & 0.0189 & \underline{0.0951} & 0.9503 & \textbf{0.9889} & \underline{0.9930} & \underline{0.0678} & \underline{3.1644} & \underline{0.5259} & \underline{0.8861} & \underline{0.9637} & \textbf{0.1979} & 3.1378 & 0.3364 & 0.5792 & 0.6973 & 0.0492 & 0.4941 & 0.7955 & \underline{0.9440} & 0.9599 \\
    \bottomrule
  \end{tabular}}
\end{table}

\end{document}